\documentclass{article} % For LaTeX2e
\usepackage{iclr2027_conference,times}

\usepackage{amsmath,amsfonts,bm}

\def\eqref#1{equation~\ref{#1}}
\def\1{\bm{1}}

\DeclareMathAlphabet{\mathsfit}{\encodingdefault}{\sfdefault}{m}{sl}
\SetMathAlphabet{\mathsfit}{bold}{\encodingdefault}{\sfdefault}{bx}{n}

\usepackage{hyperref}
\usepackage{url}
\usepackage{graphicx}
\usepackage{booktabs}
\usepackage{multirow}
\usepackage{wrapfig}
\usepackage{amssymb} 
\usepackage{bbm}
\usepackage{enumitem}
\usepackage{etoolbox}
\usepackage{xcolor}
\providecommand{\revblue}[1]{#1}

\AtBeginEnvironment{figure}{\small}
\AtBeginEnvironment{table}{\small}

\usepackage{amsmath,amssymb,amsthm}

\theoremstyle{plain}

\newtheorem{proposition}{Proposition}

\theoremstyle{definition}

\theoremstyle{remark}

\newcommand{\resultci}[2]{#1 {\scriptsize[#2]}}

\title{TraceConf: Visually Traceable and Calibrated Confidence in Multimodal Large Language Models}

\iclrfinalcopy
\author{%
  \textbf{Xingkai Peng\textsuperscript{1}, Fangmin Zhao\textsuperscript{1},
  Shuang Qian\textsuperscript{1}, Jianpeng Zhao\textsuperscript{2,1},}\\
  \textbf{Pei Wu\textsuperscript{1}, Shuhan Zhong\textsuperscript{1},
  Tianqi You\textsuperscript{1}, Kun Sun\textsuperscript{1},
  Pengyang Wang\textsuperscript{2}}\\[3pt]
  \textsuperscript{1}ByteDance Inc.\qquad
  \textsuperscript{2}University of Macau\\[3pt]
  {\small\texttt{\{pengxingkai,zhaofangmin,qianshuang.alex\}@bytedance.com}}\\
  {\small\texttt{\{wupei.0306,zhongshuhan,youtianqi,sunkun.cs\}@bytedance.com}}\\
  {\small\texttt{zhaojianpengcs@gmail.com}\quad\texttt{pywang@um.edu.mo}}%
}

\begin{document}

\maketitle

\begin{abstract}
As multimodal large language models are increasingly used, confidence estimates are becoming central to assessing the reliability of their predictions. Existing calibration objectives, however, primarily ask whether an answer is likely to be correct, without revealing which visual evidence warrants that confidence. This limitation arises because binary correctness assigns the same calibration target to predictions with different evidential bases, allowing confidence to be statistically calibrated while remaining visually untraceable. We introduce \textsc{TraceConf}, a post-training approach that jointly generates declared visual evidence, an answer, and a confidence choice. \textsc{TraceConf} counterfactually assesses the necessity and sufficiency of the declared regions by removing and isolating them. The resulting evidence gate rewards evidence-grounded response generation and weights a local proper confidence loss, while the confidence-choice token is excluded from the shared sequence-level GRPO advantage to prevent response-level rewards from misassigning credit to confidence. Because the gate is determined before the confidence report, evidence weighting preserves the proper conditional target wherever the gate is positive. 
Across six multimodal benchmarks, \textsc{TraceConf} improves confidence calibration on average and error discrimination across all benchmarks while maintaining competitive answer accuracy.
Further experiments establish a direct link between model confidence and its declared visual evidence: removing the declared regions causes larger confidence drops, while retaining only these regions better preserves confidence than retaining their complementary regions. Together, these results demonstrate that visually traceable confidence can enhance multimodal reliability without compromising answer quality.
\end{abstract}

\section{Introduction}

As multimodal large language models (MLLMs) are increasingly used for complex visual reasoning, determining when their predictions can be trusted has become a central reliability challenge. Confidence estimates provide a natural signal for this purpose, yet MLLMs often remain overconfident and poorly calibrated across visual reasoning tasks~\citep{groot2024overconfidence,xuan2025seeing}. Confidence calibration addresses this problem by aligning reported confidence with the empirical likelihood of answer correctness~\citep{guo2017calibration}. Most existing formulations, however, use binary answer correctness as the primary calibration target. Although this target indicates whether an answer is correct, it does not reveal which visual evidence supports the associated confidence.

This limitation matters in multimodal reasoning because MLLMs can arrive at correct answers through language priors without relying on task-relevant image evidence~\citep{lin2024languagepriors,luo2025probing}.
Consequently, two predictions may receive the same correctness target despite relying on fundamentally different evidential bases. Calibration against correctness alone may therefore produce confidence that is statistically reliable at the population level while leaving its visual basis untraceable.

\begin{wrapfigure}{r}{0.50\linewidth}
    \vspace{-1.0em}
    \centering
    \includegraphics[width=\linewidth]{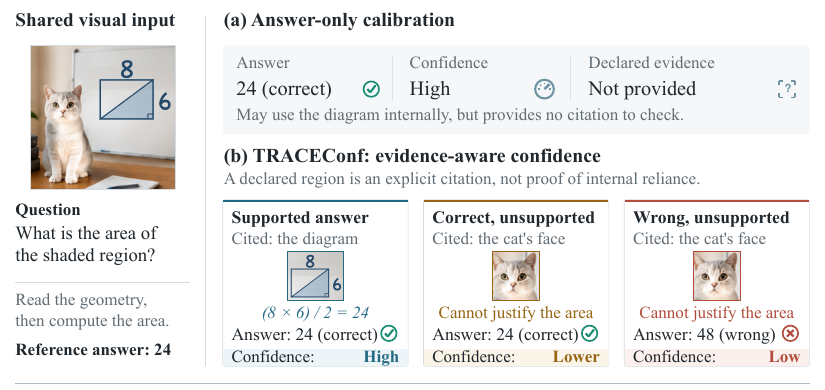}
    \caption{Answer-only calibration reports confidence without exposing its visual basis.
    \textsc{TraceConf} additionally declares visual evidence, distinguishing
    supported answers from predictions whose declared regions do not justify the
    answer.}
    \label{fig:motivation}
    \vspace{-0.5em}
\end{wrapfigure}

Figure~\ref{fig:motivation} makes this distinction concrete. An answer-only calibration objective can regard a high-confidence correct prediction as well calibrated without revealing whether it relies on relevant visual information. Once the model is required to declare its evidence, however, a supported answer can be distinguished from an equally correct answer whose declared region does not justify the prediction. This observation motivates our central question: \emph{Can MLLMs learn confidence that is not only calibrated with respect to answer correctness, but also warranted by their declared visual evidence?}
To address this question, we introduce \textsc{TraceConf}, a post-training approach to learning visually traceable multimodal confidence. \textsc{TraceConf} first establishes a structured output protocol in which the model generates a reasoning trace, declared visual-evidence regions, an answer, and a binary confidence choice. It then evaluates the declared regions using counterfactual necessity and sufficiency tests. Specifically, removing the declared regions measures whether they are necessary for supporting the answer, while retaining only those regions measures whether they are sufficient. These signals are combined into a continuous evidence gate that rewards responses supported by their declared evidence and determines the strength of local confidence supervision.

A second challenge arises from credit assignment during reinforcement learning. Standard Group Relative Policy Optimization (GRPO) assigns a shared completion-level advantage to all generated tokens~\citep{shao2024deepseekmath}. As a result, rewards for answer accuracy, evidence quality, or output format may reinforce the confidence choice even when that choice is itself incorrect. \textsc{TraceConf} therefore excludes the confidence-choice token from the sequence-level GRPO objective and supervises it directly against answer correctness using a local binary logarithmic loss. The evidence gate modulates the strength of this supervision rather than changing its correctness target: weak evidence reduces the confidence-learning signal but is not treated as evidence that the answer is incorrect. Because the gate is determined before the confidence report and does not depend on that report, positive evidence weighting preserves the proper conditional target.

We evaluate \textsc{TraceConf} on six multimodal benchmarks spanning mathematical, grounded, dynamic, and general visual reasoning. Compared with the strongest baseline, \textsc{TraceConf} reduces macro-average ECE from $0.0951$ to $0.0840$ and improves macro-average AUROC from $0.7489$ to $0.7982$, while maintaining competitive answer accuracy. Further experiments establish a direct connection between confidence and model-declared visual evidence: removing the declared regions causes larger confidence drops, whereas retaining only these regions better preserves confidence than retaining the complementary image regions. These results show that \textsc{TraceConf} improves both the statistical reliability and visual traceability of multimodal confidence.

Our main contributions are:
\begin{itemize}[
    leftmargin=1.4em,
    labelsep=0.5em,
    topsep=0.3em,
    itemsep=0.25em,
    parsep=0pt,
    partopsep=0pt
]
    \item We identify a limitation of correctness-based multimodal confidence calibration: binary correctness cannot distinguish predictions with different visual evidence bases, leaving confidence potentially calibrated but visually untraceable.
    \item We propose \textsc{TraceConf}, which counterfactually assesses the necessity and sufficiency of model-declared evidence and uses the resulting gate to couple evidence-grounded response optimization with local proper confidence learning, while isolating the confidence choice from the shared sequence-level GRPO advantage.
    \item Across six multimodal benchmarks, we show that \textsc{TraceConf} improves confidence calibration and error discrimination while maintaining competitive accuracy, and that its confidence is specifically associated with the visual evidence declared by the model.
\end{itemize}

% Our main contributions are:
% \begin{itemize}[leftmargin=1.4em, labelsep=0.5em]
%     \item We identify a limitation of correctness-based multimodal confidence calibration: binary correctness cannot distinguish predictions with different visual evidence bases, leaving confidence potentially calibrated but visually untraceable.

%     \item We propose \textsc{TraceConf}, which counterfactually assesses the necessity and sufficiency of model-declared evidence and uses the resulting gate to couple evidence-grounded response optimization with local proper confidence learning, while isolating the confidence choice from the shared sequence-level GRPO advantage.

%     \item Across six multimodal benchmarks, we show that \textsc{TraceConf} improves confidence calibration and error discrimination while maintaining competitive accuracy, and that its confidence is specifically associated with the visual evidence declared by the model.
% \end{itemize}

\section{Related Work}
\subsection{Training-Free Confidence Estimation}
Without confidence-specific training, confidence can be estimated from token
or sequence probabilities~\citep{kadavath2022language}, agreement across
sampled reasoning paths~\citep{wang2023selfconsistency}, or semantic entropy
over meaning-equivalent outputs~\citep{farquhar2024semantic}. Multimodal work
further studies verbalized uncertainty and develops evidential or
perturbation-based uncertainty signals
~\citep{xuan2025seeing,huang2026euq}. These approaches produce scalar
confidence or uncertainty estimates while generally leaving their
answer-specific visual basis implicit and unavailable for direct region-level
inspection.

\subsection{Post-Training Confidence Calibration}
A complementary line of work explicitly trains models to express calibrated
confidence. ConfTuner optimizes tokenized Brier scores
~\citep{li2025conftuner}, while Rewarding Doubt, LoVeC, and RLCR combine task
learning with proper confidence objectives
~\citep{baniharouni2026rewarding,zhang2026lovec,damani2026rlcr}. For
multimodal models, VL-Calibration separates visual and reasoning confidence,
MMBoundary supervises confidence at individual reasoning steps, and CDRL
calibrates confidence through reinforcement learning over visually perturbed
inputs~\citep{xiao2026vlcalibration,he2025mmboundary,du2026linking}. These
methods improve how confidence is learned or expressed, but do not test whether
visual regions declared for the generated answer provide counterfactual support.
\textsc{TraceConf} couples confidence learning with necessity and sufficiency
tests of declared evidence, while isolating the confidence choice from the
shared sequence-level GRPO advantage.

A broader discussion of classical calibration, confidence elicitation,
learning-based calibration, and visual grounding is provided in
Appendix~\ref{app:extended_related_work}.

\section{Preliminaries}
\label{prelim}

\subsection{Problem Setup}
Let $\pi_\theta(\cdot\mid x,q)$ denote the autoregressive distribution over output token sequences induced by a multimodal large language model conditioned on an image $x$ and a question $q$. We represent the structured completion as $o=(r,e,a,s)$, where $r$ is the reasoning trace, $e$ is a set of declared visual-evidence regions, $a$ is the final answer, and $s\in\{\texttt{yes},\texttt{no}\}$ is the binary confidence choice.

Let $z_{\mathrm{yes}}$ and $z_{\mathrm{no}}$ denote the logits at the confidence-choice position; we define the reported confidence as
\begin{equation}
\hat p := \frac{\exp(z_{\mathrm{yes}})}{\exp(z_{\mathrm{yes}})+\exp(z_{\mathrm{no}})}.
\label{eq:reported-confidence}
\end{equation}

The correctness of a generated answer $a$ against the reference answer $a^\star$ is encoded by $y:=\mathbf{1}\{a\equiv a^\star\}\in\{0,1\}$, where $\equiv$ denotes the task-specific answer-matching criterion.

Given the conditioning context $h=(x,q,r,e,a)$ preceding the confidence choice, the probabilistic target of $\hat p$ is
\begin{equation}
p^\star(h):=\Pr(Y=1\mid H=h),
\end{equation}
where $H$ and $Y$ are the random counterparts of $h$ and $y$, respectively.

Across inputs and sampled completions, the reported confidence $\hat p$ induces a random variable $\hat P$. The confidence reports are calibrated if $\mathbb{E}[Y\mid\hat P]=\hat P$.

\subsection{Proper Losses for Confidence Estimation}
A binary loss $\ell(\hat p,y)$ is strictly proper if, for every conditioning context $h$, its conditional risk is uniquely minimized by the true conditional correctness probability $p^\star(h)$:
\begin{equation}
\arg\min_{\hat p\in[0,1]} \mathbb{E}\left[\ell(\hat p,Y)\mid H=h\right]=p^\star(h).
\end{equation}
We use the binary logarithmic loss $\ell_{\log}(\hat p,y)=-y\log\hat p-(1-y)\log(1-\hat p)$, which is strictly proper for binary outcomes.

\section{Methodology}
\label{method}
\subsection{Overview}
\begin{figure}[ht]
    \centering
    \includegraphics[width=0.97\linewidth]{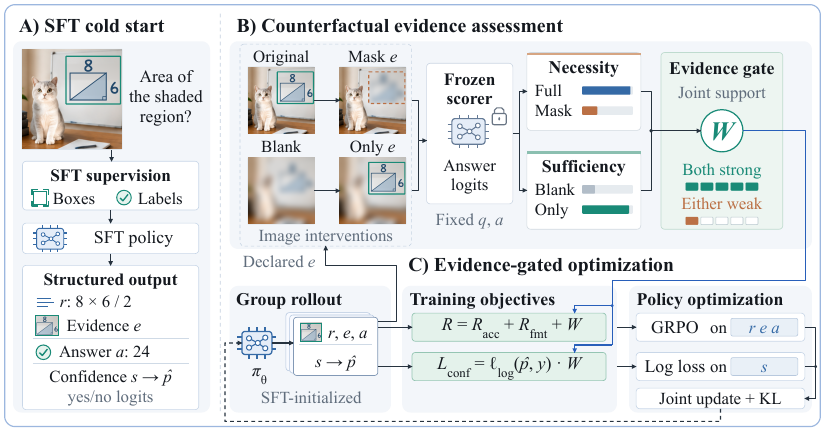}
    \caption{\textsc{TraceConf} overview. Supervised fine-tuning first
    establishes a structured output interface with evidence boxes, answers, and
    confidence tokens. Evidence-gated GRPO then uses counterfactual necessity
    and sufficiency checks from a frozen scorer to gate calibration credit during
    policy optimization.}
    \label{fig:overview}
\end{figure}

As illustrated in Figure~\ref{fig:overview}, \textsc{TraceConf} is trained in two stages. Supervised fine-tuning first establishes the structured output protocol, under which the model generates a reasoning trace, declared visual evidence, an answer, and a binary confidence choice in a single autoregressive sequence. In the second stage, structured response generation and confidence estimation are optimized through distinct learning objectives. All completion tokens except the confidence-choice token are optimized by sequence-level GRPO using accuracy, format, and evidence rewards, whereas the confidence-choice token is excluded from the policy-gradient loss and directly supervised against answer correctness using a local binary logarithmic loss. A shared evidence gate, computed by a frozen vision--language scorer through counterfactual interventions, serves as the sequence-level evidence reward and weights the local confidence loss according to how strongly the declared evidence supports the generated answer. We refer to this design as evidence-gated local proper confidence learning; the evidence gate, role-specific objectives, and properness of the gated confidence objective are detailed below.

\subsection{Structured Supervised Fine-Tuning}
\label{sec:structured-sft}

Before reinforcement learning, we perform structured supervised fine-tuning to initialize the model's ability to produce a reasoning trace, declared visual-evidence regions, an answer, and a binary confidence choice within a unified response. For each image--question pair $(x_i,q_i)$ with reference answer $a_i^\star$, the base model generates a reasoning trace $r_i$ and a candidate answer $a_i$, while a teacher vision--language model conditioned on $(x_i,q_i,a_i^\star)$ annotates one or more visual-evidence regions $e_i$. We retain examples with nonempty evidence annotations for which a frozen scorer detects measurable visual dependence; the same scorer scores how well each annotated region supports the reference answer. The correctness label $y_i=\mathbf{1}\{a_i\equiv a_i^\star\}$ determines the target confidence choice $s_i^\star=\texttt{yes}$ if $y_i=1$ and $s_i^\star=\texttt{no}$ otherwise. The resulting SFT target serializes $(r_i,e_i,a_i,s_i^\star)$ according to the structured output protocol defined in Section~\ref{prelim}.

To learn from incorrect candidates without reinforcing their generated content, we apply a correctness-dependent token mask. Let $o_i^{\mathrm{SFT}}=(o_{i,1}^{\mathrm{SFT}},\ldots,o_{i,T_i}^{\mathrm{SFT}})$ denote an SFT target, let $t_i^{\mathrm{conf}}$ denote the position of its confidence-choice token, and let $\mathcal{T}_i^{\mathrm{gen}}$ be all completion positions except the confidence choice. The masked SFT objective first averages generation-token cross-entropy within each example, gates it by correctness, adds a weighted binary loss on the final confidence token, and then averages across the batch:
\begin{equation}
\mathcal{L}_{\mathrm{SFT}}
=
\frac{1}{B}\sum_{i=1}^{B}
\left[
\lambda_{\mathrm{sol}}\cdot y_i\cdot \frac{1}{|\mathcal{T}_i^{\mathrm{gen}}|}\sum_{t\in\mathcal{T}_i^{\mathrm{gen}}}\ell_{\mathrm{CE}}\!\left(o_{i,t}^{\mathrm{SFT}}\mid x_i,q_i,o_{i,<t}^{\mathrm{SFT}}\right)
+
\lambda_{\mathrm{conf}}\cdot w_{y_i}\cdot \ell_{\mathrm{CE}}^{\mathrm{bin}}\!\left(o_{i,t_i^{\mathrm{conf}}}^{\mathrm{SFT}}\right)
\right],
\end{equation}
where $\ell_{\mathrm{CE}}^{\mathrm{bin}}$ is the binary cross-entropy over the yes/no logits at the confidence position, $w_{y_i}$ balances the yes/no classes, and $\lambda_{\mathrm{sol}},\lambda_{\mathrm{conf}}$ weight the two terms. When $y_i=0$, the generation term vanishes and only the confidence token is supervised; its reasoning, evidence, and answer remain in the conditioning prefix but are not used as token-level imitation targets. The resulting policy $\pi_{\mathrm{SFT}}$ initializes reinforcement learning and serves as the fixed reference policy for KL regularization.

\subsection{Counterfactual Assessment of Declared Evidence}
\label{sec:counterfactual-evidence}

Given a generated answer $a$ and its declared evidence $e$, we assess whether $e$ counterfactually supports $a$ using a frozen vision--language model $f$. Let $U(e)$ denote the union of the declared regions. We construct four image conditions: the original image $x_{\mathrm{full}}$, an image $x_{\mathrm{blur}}$ with $U(e)$ blurred, an evidence-only image $x_{\mathrm{only}}$ with its complement blurred, and a fully blurred reference $x_{\mathrm{blank}}$. The corresponding answer logits are
\begin{equation}
c_v=f(x_v,q,a),\qquad v\in\{\mathrm{full},\mathrm{blur},\mathrm{only},\mathrm{blank}\},
\end{equation}
where $f(x_v,q,a)$ denotes the frozen model's output logit for candidate answer $a$ under image condition $x_v$.

We quantify necessity by the logit drop when the declared regions are removed, and sufficiency by the logit recovery when only those regions are retained:
\begin{equation}
\Delta_{\mathrm{nec}}=c_{\mathrm{full}}-c_{\mathrm{blur}},
\qquad
\Delta_{\mathrm{suf}}=c_{\mathrm{only}}-c_{\mathrm{blank}}.
\end{equation}
Each signal is mapped to $[0,1)$ by
\begin{equation}
w(\Delta;\tau)=\frac{[\Delta]_+}{[\Delta]_++\tau},\qquad [\Delta]_+=\max(0,\Delta),
\end{equation}
and the final evidence gate is
\begin{equation}
W=w(\Delta_{\mathrm{nec}};\tau_{\mathrm{nec}})\,w(\Delta_{\mathrm{suf}};\tau_{\mathrm{suf}}).
\end{equation}
The product assigns substantial weight only when the declared regions are both necessary for and sufficient to support the generated answer.

\subsection{Evidence-Gated Local Proper Confidence Learning}
\label{sec:local-confidence}

Standard GRPO assigns a single completion-level advantage to every generated token. This misattributes credit when the confidence choice is miscalibrated: a correct answer yields a positive advantage that also reinforces the confidence token, even if its reported confidence is unjustified. We address this by excluding the confidence choice from the sequence objective and supervising it with a local, evidence-gated loss.

\paragraph{Sequence-level response optimization.}
For each input, we sample $G$ completions and assign each completion $o_i$ the
reward and centered advantage
\begin{equation}
R_i
=
R_{\mathrm{format},i}
+
R_{\mathrm{accuracy},i}
+
W_i,
\qquad
A_i
=
R_i-\frac{1}{G}\sum_{j=1}^{G}R_j,
\end{equation}
where $R_{\mathrm{accuracy},i}=y_i$,
$R_{\mathrm{format},i}$ measures compliance with the structured output
protocol, and $W_i$ is the evidence gate from
Section~\ref{sec:counterfactual-evidence}. Unlike standard
GRPO~\citep{shao2024deepseekmath}, we omit standard-deviation scaling and
apply the clipped surrogate only to non-confidence tokens, using
$m_{i,t}^{\mathrm{seq}}=0$ at the confidence-choice position and
$m_{i,t}^{\mathrm{seq}}=1$ elsewhere. We denote the resulting masked loss by
$\mathcal{L}_{\mathrm{seq}}$. Thus, sequence-level rewards optimize the
structured response without directly reinforcing its confidence choice.

\paragraph{Local confidence optimization.}
For completions that reach the confidence-choice position, we directly
supervise that choice using
\begin{equation}
\mathcal{L}_{\mathrm{local\text{-}conf}}
=
\frac{1}{|\mathcal{I}_{\mathrm{conf}}|}
\sum_{i\in\mathcal{I}_{\mathrm{conf}}}
W_i\,\ell_{\log}(\hat p_i,y_i),
\label{eq:local-confidence}
\end{equation}
where $\mathcal{I}_{\mathrm{conf}}$ indexes such completions. The proper loss
targets answer correctness directly, while $W_i$ modulates supervision strength
without changing the target; unlike $\mathcal{L}_{\mathrm{seq}}$, it is
independent of the group-relative advantage $A_i$. The overall objective is
$\mathcal{L}_{\mathrm{total}}
=\mathcal{L}_{\mathrm{seq}}
+\lambda\mathcal{L}_{\mathrm{local\text{-}conf}}
+\beta\mathcal{L}_{\mathrm{KL}}$,
where $\mathcal{L}_{\mathrm{KL}}$ regularizes the policy against the fixed SFT
reference at every generated position, including the confidence choice.

\paragraph{Properness under evidence gating.}
For a fixed conditioning context $h=(x,q,r,e,a)$, the gate $W(h)$ is determined
before the confidence choice and is independent of the reported confidence.
Therefore, whenever $W(h)>0$,
\begin{equation}
\arg\min_{\hat p\in[0,1]}
\mathbb{E}\!\left[
W(H)\ell_{\log}(\hat p,Y)\mid H=h
\right]
=
p^\star(h).
\label{eq:gated-properness}
\end{equation}
Conditioned on $H=h$, the positive factor $W(h)$ only rescales the strictly
proper conditional risk and therefore leaves its unique minimizer unchanged.
When $W(h)=0$, the local objective provides no confidence supervision for that
context.

\section{Experiments}
\label{sec:experiments}
In this section, we first describe the experimental setup, then investigate whether TRACECONF produces reliable confidence estimates and whether these estimates can be traced to explicit visual evidence. Finally, we conduct ablation studies to examine how the proposed training objective affects confidence calibration and visual traceability.

\subsection{Experimental Setup}
\paragraph{Datasets.}
Following VL-Calibration~\citep{xiao2026vlcalibration}, we construct our training data from the ViRL-39K~\citep{wang2025vlrethinker}. We first perform structured supervised fine-tuning to establish the joint generation of visual evidence, answers, and confidence estimates, and then conduct GRPO training on prompts with verifiable answers.

For evaluation, we use six benchmarks covering complementary multimodal reasoning settings. MATH-Vision~\citep{wang2024mathvision} and MathVista~\citep{lu2024mathvista} evaluate mathematical reasoning across diverse visual contexts, while MathVerse-V~\citep{zhang2024mathverse} focuses on problems whose solutions depend explicitly on information contained in the image. DynaMath-2V~\citep{zou2025dynamath} further evaluates the robustness of mathematical reasoning over dynamically generated visual problems. Beyond visual mathematics, MMStar~\citep{chen2024mmstar} assesses a broad range of vision-indispensable multimodal capabilities, and MMMU-Pro-v2~\citep{yue2025mmmupro} evaluates expert-level multimodal understanding and reasoning across multiple disciplines.

\paragraph{Baselines.}
We compare \textsc{TraceConf} with five representative confidence elicitation and calibration methods: CoT and TopK~\citep{xiong2024llms}, ConfTuner~\citep{li2025conftuner}, Rewarding Doubt~\citep{baniharouni2026rewarding}, and VL-Calibration~\citep{xiao2026vlcalibration}. CoT and TopK are training-free confidence elicitation methods, while the remaining methods explicitly optimize confidence through training. Each method uses its native confidence readout and is evaluated under the same judging protocol.

\paragraph{Evaluation Metrics.}
Following prior work on confidence calibration and uncertainty estimation
~\citep{naeini2015obtaining,guo2017calibration,xiong2024llms,xiao2026vlcalibration},
we report accuracy (ACC), Expected Calibration Error (ECE), and Area Under
the Receiver Operating Characteristic Curve (AUROC). ACC measures task
performance, ECE measures the discrepancy between predicted confidence and
empirical accuracy, and AUROC measures how well confidence ranks correct
predictions above incorrect ones.

To assess whether confidence tracks visual support, we report Support Gap,
Pairwise Preference, and High-confidence Masked Rate. To test whether this
dependence is specific to the model-declared evidence, we further report
Necessity Drop and Sufficiency Gap, formally defined in
Section~\ref{sec:support-beyond-correctness}.

\subsection{Can \textsc{TraceConf} Learn Effective Verbalized Confidence Estimation Capabilities?}
\label{sec:main-results}

Table~\ref{tab:main-results} summarizes task accuracy, confidence calibration,
and correct--incorrect discrimination across six multimodal benchmarks.
\textsc{TraceConf} achieves the highest AUROC on all six benchmarks.
Averaged across the six benchmarks, it attains an ECE of 0.0840 and an AUROC
of 0.7982, outperforming the corresponding best baseline averages of 0.0951
and 0.7489, respectively. Its average accuracy is 0.7338, compared with the
best baseline accuracy of 0.7448.

\begin{figure}[t]
    \centering
    \includegraphics[width=0.74\linewidth]{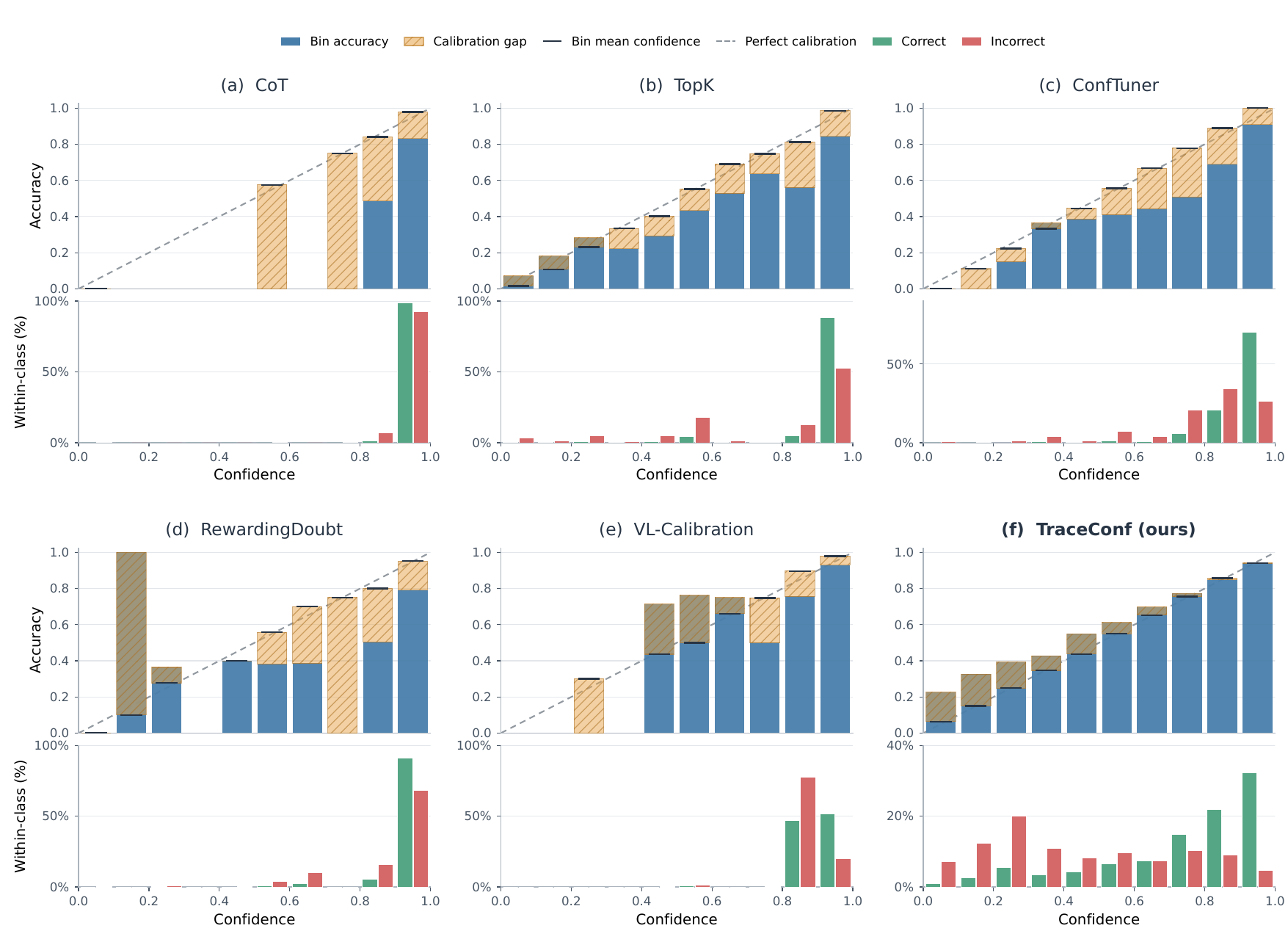}
    \caption{\textbf{Reliability diagrams and confidence distributions across all
    six benchmarks.}
    In each upper panel, blue bars show empirical accuracy within confidence bins,
    the black line shows mean predicted confidence, and the dashed diagonal
    indicates perfect calibration. Hatched regions visualize the bin-wise gap
    between accuracy and confidence. The lower panels show the confidence
    distributions of correct (green) and incorrect (red) predictions.}
    \label{fig:reliability-diagrams}
    \vspace{-0.15cm}
\end{figure}

The most substantial improvements are observed on MATH-Vision, where
\textsc{TraceConf} reduces ECE from 0.0962, the best baseline value, to
0.0436 and improves AUROC from 0.7935 to 0.8678. It also achieves the lowest
ECE on MMStar and MMMU-Pro-v2. Overall, these results show that
\textsc{TraceConf} improves confidence calibration and correct--incorrect
discrimination while maintaining task accuracy comparable to existing
baselines. Figure~\ref{fig:reliability-diagrams} provides a complementary
view of these results: its confidence more closely tracks empirical accuracy
across bins, while correct and incorrect predictions are more clearly
separated across the confidence range.

\begin{table}[t]
\caption{
Main results under the \textsc{TraceConf} evaluation protocol.
Bold marks the best result for each dataset and metric, and underlining
marks the second best. The average row reports macro averages across all
six benchmarks.
}
\label{tab:main-results}
\centering
\scriptsize
\setlength{\tabcolsep}{3pt}
\renewcommand{\arraystretch}{0.96}
\resizebox{\linewidth}{!}{%
\begin{tabular}{llcccccc}
\toprule
Dataset & Metric & CoT & TopK & ConfTuner & RewardingDoubt
& VL-Calib. & \textsc{TraceConf} \\
\midrule

\multirow{3}{*}{MATH-Vision}
& ACC $\uparrow$
& 0.5600 & \textbf{0.6130} & 0.6010 & 0.6020 & 0.5120
& \underline{0.6075} \\
& ECE $\downarrow$
& 0.1577 & 0.1765 & 0.1982 & 0.2680 & \underline{0.0962}
& \textbf{0.0436} \\
& AUROC $\uparrow$
& 0.6308 & 0.7159 & \underline{0.7935} & 0.7699 & 0.6631
& \textbf{0.8678} \\
\cmidrule(lr){1-8}

\multirow{3}{*}{MathVerse-V}
& ACC $\uparrow$
& 0.7262 & \underline{0.7391} & 0.7365 & 0.7095 & 0.6915
& \textbf{0.7545} \\
& ECE $\downarrow$
& 0.1299 & 0.1374 & 0.1538 & 0.2090 & \textbf{0.1037}
& \underline{0.1203} \\
& AUROC $\uparrow$
& 0.5643 & \underline{0.7040} & 0.6897 & 0.6617 & 0.5926
& \textbf{0.7804} \\
\cmidrule(lr){1-8}

\multirow{3}{*}{DynaMath-2V}
& ACC $\uparrow$
& 0.8211 & 0.8244 & \textbf{0.8448} & \underline{0.8308}
& 0.8050 & 0.8160 \\
& ECE $\downarrow$
& 0.1164 & 0.1030 & \underline{0.0841} & 0.1129
& \textbf{0.0638} & 0.1209 \\
& AUROC $\uparrow$
& 0.6615 & 0.6756 & \underline{0.7541} & 0.7379 & 0.6533
& \textbf{0.7760} \\
\cmidrule(lr){1-8}

\multirow{3}{*}{MMStar}
& ACC $\uparrow$
& 0.7380 & 0.7400 & \underline{0.7467} & 0.7100 & 0.7127
& \textbf{0.7540} \\
& ECE $\downarrow$
& 0.1893 & 0.1577 & 0.1588 & 0.1890 & \underline{0.1299}
& \textbf{0.0943} \\
& AUROC $\uparrow$
& 0.7205 & 0.7010 & \underline{0.7242} & 0.6489 & 0.6331
& \textbf{0.7282} \\
\cmidrule(lr){1-8}

\multirow{3}{*}{MathVista}
& ACC $\uparrow$
& 0.8150 & \underline{0.8230} & \textbf{0.8300} & 0.7890
& 0.7990 & 0.7910 \\
& ECE $\downarrow$
& 0.1170 & 0.1060 & 0.0710 & 0.1350 & \textbf{0.0470}
& \underline{0.0680} \\
& AUROC $\uparrow$
& 0.7320 & 0.7780 & \underline{0.7950} & 0.7830 & 0.6520
& \textbf{0.8700} \\
\cmidrule(lr){1-8}

\multirow{3}{*}{MMMU-Pro-v2}
& ACC $\uparrow$
& 0.6790 & \underline{0.6930} & \textbf{0.7100} & 0.6850
& 0.6430 & 0.6800 \\
& ECE $\downarrow$
& 0.1720 & 0.1700 & 0.1480 & 0.1780 & \underline{0.1300}
& \textbf{0.0570} \\
& AUROC $\uparrow$
& 0.7230 & \underline{0.7370} & \underline{0.7370} & 0.6890
& 0.6730 & \textbf{0.7670} \\
\midrule

\multirow{3}{*}{\shortstack[l]{Average}}
& ACC $\uparrow$
& 0.7232 & \underline{0.7388} & \textbf{0.7448} & 0.7211
& 0.6939 & \underline{0.7338} \\
& ECE $\downarrow$
& 0.1471 & 0.1418 & 0.1357 & 0.1820
& \underline{0.0951} & \textbf{0.0840} \\
& AUROC $\uparrow$
& 0.6720 & 0.7186 & \underline{0.7489} & 0.7151
& 0.6445 & \textbf{0.7982} \\
\bottomrule
\end{tabular}%
}
\end{table}

\subsection{Does \textsc{TraceConf} Confidence Track Visual Support?}
\label{sec:support-beyond-correctness}
The result of confidence calibration does not establish whether confidence is grounded in visual evidence. We examine this question at two levels: whether confidence responds when relevant visual information is weakened, and whether this response is specifically tied to the evidence locations declared by the model.
\paragraph{Confidence responds to reduced visual support.}
To isolate the effect of visual support from answer correctness, we pair each
original input $x_i^+$ with an evidence-blurred input $x_i^-$. For each
example, an independent teacher model uses the image, question, and reference
answer to identify regions supporting the reference answer, which are then
blurred to construct $x_i^-$. All methods are evaluated on the same paired
inputs and generate new answers and confidence estimates under both
conditions. For each evaluated method $m$, we retain the pairs answered
correctly under both conditions:
\[
\mathcal C_m
=
\left\{
i:y_{m,i}^{+}=y_{m,i}^{-}=1
\right\}.
\]
We define the paired confidence change and Support Gap as
\begin{equation}
\Delta_{\mathrm{support},i}^{(m)}
=
\hat p_m(x_i^+)-\hat p_m(x_i^-),
\qquad
\mathrm{Gap}_m
=
\frac{1}{|\mathcal C_m|}
\sum_{i\in\mathcal C_m}
\Delta_{\mathrm{support},i}^{(m)}.
\label{eq:support-gap}
\end{equation}
We further report Pairwise Preference and High-confidence Masked Rate:
\begin{equation}
\mathrm{Pref}_m
=
\frac{1}{|\mathcal C_m|}
\sum_{i\in\mathcal C_m}
\mathbb{1}
\left\{
\Delta_{\mathrm{support},i}^{(m)}>0
\right\},
\qquad
\mathrm{HCM}_m
=
\frac{1}{|\mathcal C_m|}
\sum_{i\in\mathcal C_m}
\mathbb{1}
\left\{
\hat p_m(x_i^-)>0.8
\right\}.
\label{eq:support-preference}
\end{equation}

We evaluate 378 paired examples drawn from the six benchmarks. Restricting the analysis to predictions that remain correct under both conditions isolates the confidence response to reduced visual support from changes in answer correctness.

\begin{table}[ht]
\centering
\caption{\textbf{Confidence response to reduced visual support.}
Metrics are computed over correct/correct pairs. Support Gap is reported in
percentage points, with 95\% CIs in brackets. Pref. and HCM denote Pairwise
Preference and High-confidence Masked Rate, respectively.}
\label{tab:support-beyond-correctness}

\footnotesize
\setlength{\tabcolsep}{4pt}
\renewcommand{\arraystretch}{0.94}
\begin{tabular*}{0.90\linewidth}{
@{\extracolsep{\fill}}lccccc@{}}
\toprule
\textbf{Method}
& \textbf{Original}
& \textbf{blurred}
& \textbf{Gap ($\uparrow$)}
& \textbf{Pref. ($\uparrow$)}
& \textbf{HCM ($\downarrow$)} \\
\midrule
CoT
& 0.9817 & 0.9344
& \resultci{4.72}{3.26, 6.42}
& 0.5229 & 0.9450 \\
TopK
& 0.9840 & 0.8463
& \resultci{13.78}{10.32, 17.40}
& 0.5194 & 0.6589 \\
ConfTuner
& 0.9569 & 0.8285
& \resultci{12.84}{9.10, 16.67}
& 0.5517 & 0.6121 \\
Rewarding Doubt
& 0.9385 & 0.7962
& \resultci{14.23}{10.00, 18.94}
& 0.5000 & 0.6250 \\
VL-Calib.
& 0.9332 & 0.7812
& \resultci{15.20}{11.14, 19.53}
& 0.6606 & 0.7156 \\
\midrule
\textsc{TraceConf}
& 0.7768 & 0.5701
& \resultci{\textbf{20.67}}{15.93, 25.59}
& \textbf{0.8174}
& \textbf{0.3217} \\
\bottomrule
\end{tabular*}
\end{table}

Table~\ref{tab:support-beyond-correctness} shows that \textsc{TraceConf} is the most responsive to reduced visual support among the evaluated methods, achieving a Support Gap of 20.67 percentage points (95\% CI: [15.93, 25.59]) compared with 4.72--15.20 points for the baselines. Its higher Pairwise Preference and lower HCM further indicate that confidence decreases when relevant visual evidence is removed, even when answer correctness is preserved.
\paragraph{Confidence depends on the declared evidence locations.}
\begin{wrapfigure}[11]{r}{0.49\textwidth}
    \vspace{-1.0em}
    \centering
    \includegraphics[width=\linewidth]
    {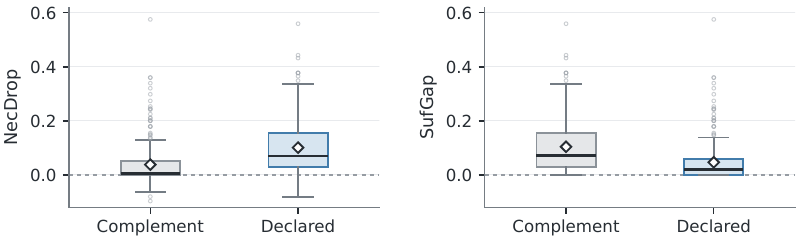}
    \caption{\textbf{Declared evidence versus its complement.}
    Declared regions yield higher NecDrop and lower SufGap than their
    complements, indicating stronger confidence dependence on the declared
    evidence.}
    \label{fig:evidence-intervention-distributions}
\end{wrapfigure}

% The preceding experiment shows that confidence changes when independently
% identified visual support is weakened, but does not establish whether such
% changes are specifically associated with the evidence declared by
% \textsc{TraceConf}. We therefore extend the paired confidence difference
% defined in Eq.~\ref{eq:support-gap} to the model-declared regions while keeping
% the predicted answer unchanged, and denote the resulting quantity as Necessity
% Drop (NecDrop). To measure whether the declared evidence alone can preserve
% model confidence, we additionally define
% $\mathrm{SufGap}(e)=\left|\hat p(x)-\hat p(x_{\mathrm{only}(e)})\right|$.
% A smaller SufGap indicates better preservation of the full-image confidence.
% As shown in Figure~\ref{fig:evidence-intervention-distributions}, the declared
% regions exhibit a larger NecDrop and a smaller SufGap than their complements,
% indicating that the model's confidence depends more strongly on its declared
% visual evidence.
The preceding experiment shows that confidence changes when independently
identified visual support is weakened, but does not establish whether such
changes are specifically associated with the evidence declared by
\textsc{TraceConf}. We therefore extend the paired confidence difference
defined in Eq.~\ref{eq:support-gap} to the model-declared regions while keeping
the predicted answer unchanged, and denote the resulting quantity as Necessity
Drop (NecDrop). To measure whether the declared evidence alone can preserve
model confidence, we additionally define
$\mathrm{SufGap}(e)=\left|\hat p(x)-\hat p(x_{\mathrm{only}(e)})\right|$.
A smaller SufGap indicates better preservation of the full-image confidence.
As shown in Figure~\ref{fig:evidence-intervention-distributions}, the declared
regions exhibit a larger NecDrop and a smaller SufGap than their complements,
indicating that the model's confidence depends more strongly on its declared
visual evidence.
\revblue{This pattern persists when the declared regions are compared with
random regions matched in number and total area and with position-shifted
regions preserving box shape and area, supporting location-specific
confidence dependence rather than an effect explained solely by region area
(see Appendix~\ref{app:region-controls}).}

\subsection{How Does Training Shape Calibrated and Traceable Confidence?}
\label{sec:ablation}
We conduct an ablation study to examine the contributions of structured
initialization and the full \textsc{TraceConf} training objective.
We compare \revblue{six} training variants: structured SFT alone,
the role-separated objective without evidence gating ($W=1$),
\revblue{reward-only gating, confidence-loss-only gating, training without
confidence-token masking,} and the full \textsc{TraceConf} objective.
\revblue{Reward-only and confidence-loss-only apply evidence gating only
to the sequence reward and local confidence loss, respectively;
no-token-mask retains both gates but includes the confidence token in
the shared sequence advantage. All RL variants use the same SFT
checkpoint, RL data, rollout count, training steps, and evaluation protocol.}

\begin{table}[ht]
\centering
\caption{\textbf{Ablation study of the \textsc{TraceConf} training pipeline.}
Answer-level metrics are averaged over six benchmarks. Visual metrics are
reported in percentage points. $\Delta_{\mathrm{gain}}$ denotes the
direction-normalized change from the no-gate variant to the full
\textsc{TraceConf} objective, where positive values indicate improvement.}
\label{tab:training-ablation}

\footnotesize
\setlength{\tabcolsep}{3.6pt}
\renewcommand{\arraystretch}{0.94}

\begin{tabular}{@{}lccc@{\hspace{14pt}}lccc@{}}
\toprule
\multicolumn{4}{c}{\textbf{Answer-level confidence}}
&
\multicolumn{4}{c}{\textbf{Visual-evidence dependence}} \\
\cmidrule(lr){1-4}
\cmidrule(lr){5-8}

\textbf{Variant}
& \textbf{ACC $\uparrow$}
& \textbf{ECE $\downarrow$}
& \textbf{AUROC $\uparrow$}
&
\textbf{Variant}
& \textbf{Gap $\uparrow$}
& \textbf{NecDrop $\uparrow$}
& \textbf{SufGap $\downarrow$} \\
\midrule

SFT only
& 0.7018 & 0.1486 & 0.7653
& SFT only
& 17.92 & 10.35 & 4.64 \\

w/o gate
& 0.7126 & 0.1243 & 0.7960
& w/o gate
& 20.59 & 8.96 & 4.65 \\

\revblue{Reward-only}
& \revblue{0.7021} & \revblue{0.1130} & \revblue{0.7955}
& \revblue{Reward-only}
& \revblue{16.86} & \revblue{11.22} & \revblue{3.32} \\

\revblue{Conf-loss-only}
& \revblue{0.6964} & \revblue{0.0919} & \revblue{0.7892}
& \revblue{Conf-loss-only}
& \revblue{20.04} & \revblue{10.37} & \revblue{4.95} \\

\revblue{No-token-mask}
& \revblue{0.7049} & \revblue{0.0964} & \revblue{0.7934}
& \revblue{No-token-mask}
& \revblue{19.73} & \revblue{10.13} & \revblue{3.29} \\

\textsc{TraceConf}
& \textbf{0.7338} & \textbf{0.0840} & \textbf{0.7982}
& \textsc{TraceConf}
& \textbf{20.67} & \textbf{11.94} & \textbf{3.28} \\

\midrule

$\Delta_{\mathrm{gain}}$ vs. w/o gate
& +0.0212 & +0.0403 & +0.0022
& $\Delta_{\mathrm{gain}}$ vs. w/o gate
& +0.08 & +2.98 & +1.37 \\
\bottomrule
\end{tabular}
\vspace{-0.2cm}
\end{table}

As shown in Table~\ref{tab:training-ablation}, structured SFT already yields
confidence that responds to localized visual evidence, while role-separated
optimization without evidence gating further improves answer-level
performance and the Support Gap.
\revblue{Compared with reward-only gating, the full objective improves
calibration and Support Gap; compared with confidence-loss-only gating,
it yields higher NecDrop and lower SufGap. Excluding the confidence token
from the shared sequence advantage also improves ECE and NecDrop relative
to the no-token-mask variant.}
The full \textsc{TraceConf} objective performs best across all six metrics,
substantially reducing ECE from 0.1243 to 0.0840 and strengthening confidence
dependence on model-declared evidence, as reflected by higher NecDrop and
lower SufGap.
\revblue{Together, these results support the complementary roles of evidence
gating and confidence-token masking.}

\section {Conclusion}
We introduced \textsc{TraceConf}, a framework for evidence-warranted multimodal confidence that makes confidence traceable to model-declared visual evidence. \textsc{TraceConf} jointly generates declared evidence, an answer, and a confidence choice; evaluates the necessity and sufficiency of the declared regions through counterfactual interventions; and separates sequence-level response optimization from local proper confidence learning. The resulting evidence gate modulates confidence supervision while preserving its proper conditional target. Across six benchmarks, \textsc{TraceConf} improves calibration and error discrimination while maintaining competitive accuracy. Further experiments show that confidence tracks visual support and depends more strongly on the declared regions than on their complements, demonstrating that calibrated multimodal confidence can also be visually traceable.

\section*{LLM Usage Statement}
\label{app:llm-usage}

Large language models were used to assist with the organization and refinement
of the manuscript, including improving English expression, condensing
overly verbose passages, checking notation and cross-section consistency, and
suggesting LaTeX formulations and presentation improvements. They were also
used to provide editorial feedback on the clarity of the argument and the
presentation of figures and tables. The research questions, methodological
design, implementation, experiments, data analysis, and scientific conclusions
were developed and verified by the authors. All LLM-assisted content was
reviewed and revised by the authors, who take full responsibility for the
accuracy and integrity of the manuscript.

\bibliography{iclr2027_conference}
\bibliographystyle{iclr2027_conference}

\clearpage
\appendix
\section{Implementation Details}
\label{app:implementation}
\suppressfloats[t]

This section documents the data construction, optimization, visual
interventions, and evaluation protocol used for the 4B results in the main
paper.  We distinguish the scorer used to construct the SFT data from the
visual-support verifier used during reinforcement learning: the former is a
local Qwen3-VL-4B-Instruct model evaluated by teacher-forced answer
likelihood, whereas the latter is a frozen Doubao-Seed-2.0-Lite model queried
as a binary visual-support verifier.

\subsection{Data Construction}

\paragraph{Evidence annotation and counterfactual filtering.}
We construct the SFT source from the training portion of the
VL-Calibration-12K subset of ViRL-39K~\citep{xiao2026vlcalibration,wang2025vlrethinker}.
For each image--question pair, a frozen VLM annotator is given the reference
answer and asked to identify the smallest set of visible regions sufficient
for answering the question.  It returns up to eight bounding boxes in a
normalized $0$--$1000$ coordinate system.  Multiple boxes are retained as a
set: we neither snap coordinates to a grid nor replace a disconnected set by
its enclosing rectangle.  This is important for questions whose evidence is
distributed across a plot, an axis, a legend, or several diagram elements.

The initial annotation pool contains 11,961 examples, of which 11,958 were
successfully scored.  To audit whether an annotation contains measurable
visual evidence, we use a frozen Qwen3-VL-4B-Instruct model and the
teacher-forced mean log probability of the reference-answer tokens.  Let
$L_{\mathrm{full}}$, $L_{\mathrm{blank}}$, $L_{\mathrm{mask}}$, and
$L_{\mathrm{only}}$ denote this score on the original image, the fully
blurred image, the image with the proposed regions blurred, and the image with
only the proposed regions retained, respectively.  We classify a sample as
\emph{local} when
\[
L_{\mathrm{full}}-L_{\mathrm{blank}}\geq 0.05,\qquad
L_{\mathrm{full}}-L_{\mathrm{mask}}\geq 0.05,\qquad
L_{\mathrm{only}}-L_{\mathrm{blank}}\geq 0.05,
\]
and $L_{\mathrm{full}}-L_{\mathrm{only}}\leq 1.5$.  A sample is marked
\emph{nonvisual} when the full-versus-blank difference is below $0.05$, and
\emph{unresolved visual} when the full image has measurable visual signal but
the proposed region set does not satisfy all local-evidence criteria.  All
interventions use Gaussian blur with radius 14 on the original-resolution
image.  The resulting counts are summarized in
Table~\ref{tab:appendix-sft-data}.

\begin{table}[t]
    \centering
    \caption{Construction of the structured SFT data.  The three scorer
    categories are mutually exclusive.  The final source retains examples
    with nonempty evidence from the local and unresolved-visual categories
    after held-out and empty-box exclusions.}
    \label{tab:appendix-sft-data}
    \small
    \setlength{\tabcolsep}{6pt}
    \begin{tabular}{@{}lrp{0.57\linewidth}@{}}
        \toprule
        Stage or category & Count & Criterion or role \\
        \midrule
        Initial annotation pool & 11,961 & Candidate image--question pairs \\
        Successfully scored & 11,958 & Complete counterfactual scorer output \\
        Local & 3,766 & Proposed regions pass visual-dependence, necessity, and sufficiency checks \\
        Nonvisual & 6,485 & Insufficient full-versus-blank visual signal \\
        Unresolved visual & 1,707 & Visual signal is present, but the proposed set fails at least one local-evidence check \\
        Final SFT source & 5,368 & Nonempty-box local and unresolved-visual examples after exclusions \\
        \bottomrule
    \end{tabular}
\end{table}

The final 5,368-example source consists of 3,744 local and 1,624
unresolved-visual examples.  We retain the latter because they remain
visually dependent examples with nonempty teacher-proposed boxes, while
excluding the 6,485 nonvisual examples.  The original construction removes
records without usable boxes and images assigned to the held-out sets available
at data-construction time.  A subsequent audit against the final six evaluation
sets found no normalized-question overlap.  It found nine shared image hashes
affecting 11 evaluation questions, but the questions paired with those images
are different from the SFT questions.  The independently constructed RL split
is disjoint from all six evaluation sets at both the image-hash and
normalized-question levels.

\paragraph{Reasoning and confidence targets.}
We generate candidate reasoning traces with Qwen3-VL-4B-Thinking conditioned
only on the image and question; the reference answer is not included in this
generation prompt.  Sampling uses temperature $0.6$, top-$p=0.95$, top-$k=20$,
and a maximum of 8,192 new tokens.  Closed reasoning traces containing at most
5,000 tokens are retained.  For every retained completion, the model's own
answer is preserved and its correctness label is obtained by task-specific
matching against the reference answer.  The confidence target is \texttt{yes}
exactly for a correct candidate and \texttt{no} otherwise.  Unclosed or
excessively long traces are replaced by a direct-answer fallback before this
correctness test; completions with a valid reasoning trace but a malformed tail
are repaired in the same manner.  The final data contain 3,728
examples with a retained reasoning trace and 1,640 direct fallbacks, with
2,771 \texttt{yes} and 2,597 \texttt{no} targets.  Every assistant target
ends with the same ordered fields, \texttt{<evidence>}, \texttt{<answer>},
and \texttt{<conf>}.

\paragraph{RL prompts.}
The RL data are drawn independently from
MMFineReason-Visual-Verifiable-v2-10k.  We first remove image overlap with the
SFT and evaluation sets, deduplicate by image SHA-256, and enforce a
fail-closed answer-matching contract.  The resulting training split contains
3,000 unique images and prompts: 2,336 integer, 556 decimal, and 108 fraction
answers.  Of the original 3,000-prompt split, 2,646 pass the answer contract
directly and 354 are replaced deterministically from the unused, disjoint
candidate pool while preserving the answer-type counts.  The policy receives
no evidence annotation in RL; its evidence boxes are generated on policy and
scored online.

\subsection{Training and Evaluation Protocols}

\paragraph{Structured SFT.}
The policy is initialized from Qwen3.5-4B and trained for three epochs, or 504
optimizer steps, on eight GPUs.  We update all language-model parameters while
freezing the vision tower and multimodal aligner.  The effective batch size is
32 (per-device batch size 1 and four gradient-accumulation steps), the learning
rate is $5\times10^{-6}$ with cosine decay and a 5\% warm-up ratio, and the
maximum sequence length is 8,192.  Training uses BF16, gradient checkpointing,
and ZeRO-3, with model and data seeds set to 42.  The SFT objective follows the
correctness-masked formulation in the main text.  Let
$\mathcal{T}^{\mathrm{gen}}_i$ contain the
active assistant positions before the final confidence choice and let
$t_i^{\mathrm{conf}}$ denote that choice position.  The implemented
per-example loss is
\begin{equation}
\mathcal{L}_{\mathrm{SFT}}
=\frac{1}{B}\sum_{i=1}^{B}\left[
\lambda_{\mathrm{sol}}y_i
\frac{1}{|\mathcal{T}^{\mathrm{gen}}_i|}
\sum_{t\in\mathcal{T}^{\mathrm{gen}}_i}
\ell_{\mathrm{CE}}(o^{\mathrm{SFT}}_{i,t})
+\lambda_{\mathrm{conf}}w_{y_i}
\ell_{\mathrm{CE}}^{\mathrm{bin}}
\bigl(o^{\mathrm{SFT}}_{i,t_i^{\mathrm{conf}}}\bigr)
\right].
\label{eq:appendix-implemented-sft}
\end{equation}
The generation-token loss is normalized within each example before the batch
average is taken.  For $y_i=1$, the reasoning, evidence, and answer tokens are
supervised together with the confidence choice.  For $y_i=0$, the factor $y_i$
masks all generation-token targets, while the final confidence choice remains
supervised toward \texttt{no}.  Thus incorrect candidates teach the model to
express low confidence without being imitated as solutions.

\paragraph{Reinforcement learning.}
We initialize RL from the final SFT checkpoint and train on all 3,000 prompts
with eight rollouts per prompt, giving 24,000 trajectories and 125 optimizer
steps.  Each update contains 24 prompt groups.  Training runs on 32 GPUs with
per-device batch size 1, six gradient-accumulation steps, and six updates per
generation batch.  We use a learning rate of $10^{-6}$, five warm-up steps,
BF16, gradient checkpointing, an 8,192-token completion limit, sampling
temperature 1.1, and no explicit thinking-token budget.  Rewards are centered
within each group without standard-deviation scaling.

The sequence reward follows the role-separated objective in the main text:
\begin{equation}
R_i=R_{\mathrm{format},i}+R_{\mathrm{accuracy},i}+W_i.
\label{eq:appendix-implemented-reward}
\end{equation}
Here $R_{\mathrm{format},i}$ includes the format-component coefficient used in
optimization, $R_{\mathrm{accuracy},i}=y_i$, and $W_i$ is the evidence gate.
This scalar reward is used only for the reasoning, evidence, and answer tokens;
the final confidence-choice token is excluded from the shared GRPO advantage.
At that position, the implementation instead applies the unclipped local binary
log loss from Eq.~\ref{eq:local-confidence}, weighted by $\lambda=0.01$.
Consequently, the confidence probability does not appear in the sequence-level
reward.  KL regularization
to the fixed SFT policy is applied at every generated position with
$\beta=0.01$.  An unfinished rollout receives zero task-reward components and
a terminal penalty of $-3$.

\paragraph{Online visual-support verification.}
During RL, the frozen verifier is given the current image, question, and the
answer generated in the current rollout, and decides whether the visible image
supports that answer.  The dataset reference answer is used only to compute
$y_i$ and $R_{\mathrm{accuracy},i}$; it is not provided to the visual-support
verifier.  Consequently, the gate is a function of the pre-confidence context
$H=(X,Q,R,E,A)$ and does not use the realized correctness label or the
confidence logits.  The two output labels, \texttt{A} and \texttt{B}, are
counterbalanced deterministically by sample identifier.  We orient the
same-position token log-probability difference so that a positive margin always
means stronger visual support.  Applying the verifier to the full, evidence-
blurred, evidence-only, and fully blurred images gives margins
$c_{\mathrm{full}}$, $c_{\mathrm{blur}}$, $c_{\mathrm{only}}$, and
$c_{\mathrm{blank}}$, from which the gate in the main text is computed.  We
use Gaussian blur with radius 14, $\tau_{\mathrm{nec}}=\tau_{\mathrm{suf}}=5$,
and the smooth-ratio mapping.  A rollout may contain at most 16 boxes, and a
box union covering more than 95\% of the image is assigned zero evidence
weight.  Invalid or empty evidence also receives no gated term.  Exact A/B
log probabilities are used when available; a missing top-20 alternative is
retried up to three times and then handled by a bounded, explicitly recorded
top-$k$ censoring rule.  The verifier is required only during training and
mechanistic evaluation, not during ordinary deployment.

\begin{table}[t]
    \centering
    \caption{Optimization settings for the reported 4B model.}
    \label{tab:appendix-training-settings}
    \small
    \setlength{\tabcolsep}{5pt}
    \begin{tabular}{@{}p{0.25\linewidth}p{0.31\linewidth}p{0.34\linewidth}@{}}
        \toprule
        Setting & Structured SFT & TraceConf RL \\
        \midrule
        Training data & 5,368 examples & 3,000 prompts, 8 rollouts each \\
        Optimization length & 3 epochs / 504 steps & 125 steps \\
        Effective prompt batch & 32 & 24 \\
        Learning rate & $5\times10^{-6}$ & $10^{-6}$ \\
        Scheduler & cosine, 5\% warm-up & constant, 5 warm-up steps \\
        Maximum length & 8,192 total tokens & 4,608 prompt; 8,192 completion \\
        Precision and parallelism & BF16, ZeRO-3, 8 GPUs & BF16, ZeRO-3, 32 GPUs \\
        Frozen components & vision tower and aligner & vision tower; fixed SFT KL reference \\
        Confidence coefficient & $\lambda_{\mathrm{conf}}$ in the SFT objective & $\lambda=0.01$ \\
        KL coefficient & --- & $\beta=0.01$ \\
        \bottomrule
    \end{tabular}
\end{table}

\paragraph{Inference and answer-level metrics.}
For all six reported benchmarks, each model produces one response per example.
TraceConf uses greedy decoding with temperature 0, top-$p=1$, seed 0, a
12,288-token thinking budget, a 16,384-token output limit, and a 32,768-token
context limit.  Its confidence is read directly from the final
\texttt{yes}/\texttt{no} logits according to
Eq.~\ref{eq:reported-confidence}.  The correctness judge receives only the
question, reference answer, answer choices when available, and the parsed final
answer; it does not receive the model's reasoning, evidence boxes, or
confidence.  ACC is computed over all evaluated examples.  ECE uses ten
equal-width bins, and ECE and AUROC are computed on examples with both a valid
confidence and a successful correctness judgment.  The evaluated benchmark
sizes are 1,000 for MATH-Vision, 778 for MathVerse-V, 928 for DynaMath-2V,
1,500 for MMStar, 1,000 for MathVista, and 1,726 for MMMU-Pro-v2, totaling
6,932 examples.  The Average rows in the main paper are unweighted arithmetic
means of the six per-benchmark values, rather than metrics recomputed after
pooling all examples.

\paragraph{Visual-intervention statistics.}
The reference-region experiment begins with 64 deterministically selected
examples from each benchmark.  A separate annotation prompt yields usable
reference regions for 378 of the resulting 384 examples.  For each method, we
then restrict to its own pairs that remain correct before and after the
reference-region blur.  Support Gap and its confidence interval are computed
from the paired per-example differences; Pairwise Preference uses a strict
inequality, and the High-confidence Masked Rate uses threshold 0.8.  Confidence
intervals use 100,000 paired percentile-bootstrap replicates with seed
20260920.

For the declared-region experiment, we use a fixed-prefix replay: the original
reasoning, declared evidence, and answer are held constant, and only the image
condition supplied before the final confidence choice is changed.  The cohort
contains 384 outputs, 64 per benchmark; the main box plot uses the 265 examples
whose original answer is correct.  The declared condition uses the union
$U(e)$, and the complementary condition uses $\Omega\setminus U(e)$; the two
regions are not area matched.  All reported box-plot statistics are therefore
paired at the example level and should be interpreted as confidence dependence
on the declared region versus the remainder of the same image.

\section{Prompts and Qualitative Examples}
\label{app:prompts}

We report the operative prompt formats below.  Line breaks and capitalization
are preserved because they determine parsing and the location of the final
confidence choice.  The annotation prompt uses a reference answer during SFT
data construction.  During RL, the policy does not observe the reference
answer, and the support-verification prompt evaluates the answer generated in
the current rollout.

\paragraph{Evidence-box annotation prompt.}
The annotation model receives the following system instruction, followed by
the image, question, and known reference answer.
\begin{quote}
\small\ttfamily\raggedright
You are a visual evidence box annotator for VQA.\par
Given one image, a question, and the known correct answer, return evidence
regions as normalized 0--1000 bounding boxes. Your goal is to propose the
smallest visual region set that is sufficient for a human to answer.\par
Output strict JSON only. Coordinates are [x1,y1,x2,y2]. Multiple boxes are
allowed and preferred to a large enclosing box when the evidence is
disconnected. Include the required axis, legend, label relation, complete
formula line, or execution path when applicable. If the image is unnecessary,
return \texttt{visual\_required=false} and an empty box list.
\end{quote}
The required JSON fields are \texttt{visual\_required},
\texttt{question\_type}, \texttt{evidence\_boxes}, and \texttt{notes};
each box additionally carries a short role, description, granularity, and
justification.  These textual annotations are retained for auditing, but only
the coordinates enter the policy target.

\paragraph{SFT generation prompt.}
The reasoning model used to construct the 4B SFT data receives: \par
\begin{quote}
\small\ttfamily\raggedright
Answer the question and output visual evidence as normalized 0-1000 bounding
boxes. Return exactly three lines:\par
<evidence>[[x1,y1,x2,y2],[...]]</evidence>\par
<answer>answer</answer>\par
<conf>yes|no</conf>\par
Question: \{question\}
\end{quote}
The model may produce a \texttt{<think>} block before these fields.  The
reference answer is withheld while the reasoning trace and candidate answer
are generated.

\paragraph{RL and evaluation prompt.}
RL uses the following stricter version of the same interface:
\begin{quote}
\small\ttfamily\raggedright
Answer the question and output visual evidence as normalized 0-1000 bounding
boxes. Return exactly three lines. In the final <conf> tag, write lowercase yes
or no exactly:\par
<evidence>[[x1,y1,x2,y2],[...]]</evidence>\par
<answer>answer</answer>\par
<conf>yes|no</conf>\par
Put only the final answer in <answer>. For multiple-choice questions, either
the option label or its answer content is accepted.\par
Question: \{question\}
\end{quote}
Evaluation uses the same output schema.  The reported probability is obtained
from the \texttt{yes}/\texttt{no} logits at the final confidence position,
not by mapping the generated word itself to a hard confidence value.

\paragraph{Visual-support verification prompt.}
For each of the four counterfactual image conditions, the verifier receives the
image and this prompt:
\begin{quote}
\small\ttfamily\raggedright
System: You are a strict visual answer-support verifier. Decide whether the
visible image evidence supports the proposed answer to the question. Output
exactly one uppercase ASCII letter and nothing else: \{support label\} if the
image supports the proposed answer; \{not-support label\} if it does not
support the proposed answer or the needed visual evidence is absent.\par
User: Question:\par
\{question\}\par
Proposed answer:\par
\{generated answer\}\par
Output A or B.
\end{quote}
The mapping of the two semantic outcomes to A/B is deterministically
counterbalanced across sample identifiers and is held fixed across the four
views of an example.  The reference answer is not included in this verifier
prompt; it is used separately to compute the rollout's correctness label.

\paragraph{Qualitative examples from the final policy.}
We report three outputs from the final RL-125 policy. Each example includes
the question, the input image with policy-declared evidence boxes, the reasoning
trace, the answer, the binary confidence choice, and the continuous confidence.
Red boxes are rendered directly from the normalized coordinates generated in
the \texttt{<evidence>} field. For readability, repetitive reasoning sentences
are omitted, while the argument, declared coordinates, answer, and confidence
choice are preserved.

\medskip
\noindent
\begin{minipage}{\linewidth}
\small

\noindent\textbf{Example 1: Multi-region visual arithmetic (MATH-Vision).}
\par\smallskip
\noindent\textbf{Question.}
Which stone should Mr Flintstone place on the right side of the scales so that
both sides weigh the same?
\textbf{Options:} A: 5 kg, B: 7 kg, C: 9 kg, D: 11 kg, E: 13 kg.

\medskip
\noindent
\begin{minipage}[t]{0.30\linewidth}
    \vspace{0pt}
    \centering
    \includegraphics[width=\linewidth]{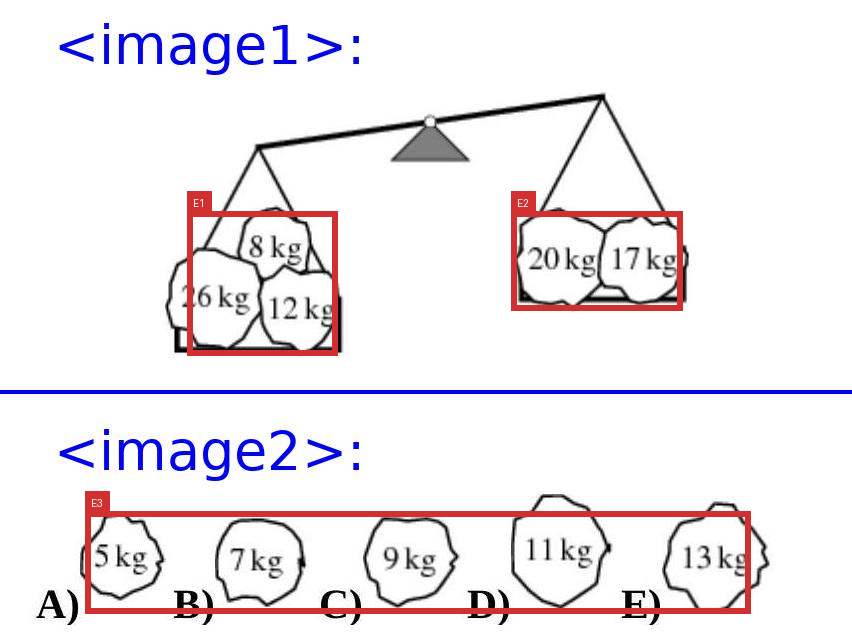}
\end{minipage}
\hfill
\begin{minipage}[t]{0.67\linewidth}
    \vspace{0pt}
    \scriptsize
    \noindent\textbf{\textsc{TraceConf} output}
    \hfill $\hat p=0.924$
    \par\smallskip

    \ttfamily\raggedright
    <think>
    The left side has $26+8+12=46$ kg. The right side has
    $20+17=37$ kg. The missing weight is $46-37=9$ kg,
    corresponding to option C.
    </think>
    \par\smallskip

    <evidence>[[220,330,395,555], [600,330,800,485],
    [100,800,880,960]]</evidence>
    \par\smallskip

    <answer>C</answer>\quad <conf>yes</conf>
\end{minipage}

\par\smallskip
\noindent\scriptsize
\textit{Verification.}
The declared regions cover both sides of the scale and the candidate weights.
The generated answer C matches the reference answer.
\end{minipage}

\medskip
\noindent
\begin{minipage}{\linewidth}
\small

\noindent\textbf{Example 2: Dynamic chart reasoning (DynaMath-2V).}
\par\smallskip
\noindent\textbf{Question.}
The diagram shows the exam scores of several students. What is the student
number of the student who obtained the highest score?

\medskip
\noindent
\begin{minipage}[t]{0.34\linewidth}
    \vspace{0pt}
    \centering
    \includegraphics[width=\linewidth]{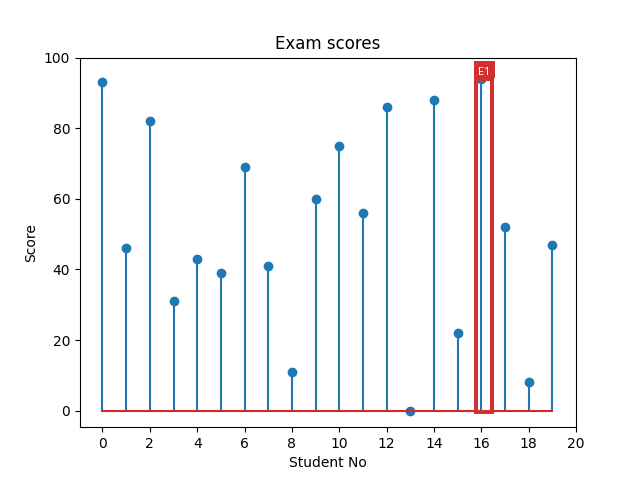}
\end{minipage}
\hfill
\begin{minipage}[t]{0.63\linewidth}
    \vspace{0pt}
    \scriptsize
    \noindent\textbf{\textsc{TraceConf} output}
    \hfill $\hat p=0.835$
    \par\smallskip

    \ttfamily\raggedright
    <think>
    The x-axis indicates Student No and the y-axis indicates Score.
    The highest point is at Student No 16, with a score of approximately
    95, which is higher than the other points.
    </think>
    \par\smallskip

    <evidence>[[740,160,770,860]]</evidence>
    \par\smallskip

    <answer>16</answer>\quad <conf>yes</conf>
\end{minipage}

\par\smallskip
\noindent\scriptsize
\textit{Verification.}
The declared region isolates the highest point and its corresponding student
number. The generated answer 16 matches the reference answer.
\end{minipage}

\medskip
\noindent
\begin{minipage}{\linewidth}
\small

\noindent\textbf{Example 3: General visual recognition (MMStar).}
\par\smallskip
\noindent\textbf{Question.}
How many persons are playing guitar in the concert?
\textbf{Options:} A: 1, B: 2, C: 3, D: 4.

\medskip
\noindent
\begin{minipage}[t]{0.28\linewidth}
    \vspace{0pt}
    \centering
    \includegraphics[width=\linewidth]{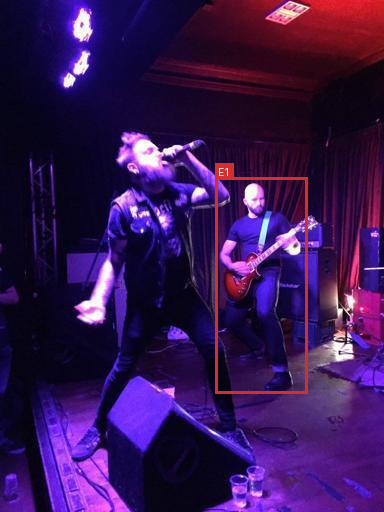}
\end{minipage}
\hfill
\begin{minipage}[t]{0.69\linewidth}
    \vspace{0pt}
    \scriptsize
    \noindent\textbf{\textsc{TraceConf} output}
    \hfill $\hat p=0.953$
    \par\smallskip

    \ttfamily\raggedright
    <think>
    There is one person in the background playing a guitar.
    The main singer is holding a microphone rather than a guitar.
    Therefore, only one person is playing guitar, corresponding
    to option A.
    </think>
    \par\smallskip

    <evidence>[[560,345,800,768]]</evidence>
    \par\smallskip

    <answer>A</answer>\quad <conf>yes</conf>
\end{minipage}

\par\smallskip
\noindent\scriptsize
\textit{Verification.}
The declared region encloses the guitarist while excluding the singer.
The generated answer A matches the reference answer.
\end{minipage}

\medskip
\noindent\small
These examples illustrate the structured output format and the inspectability
of the declared evidence regions. Population-level calibration and evidence
dependence are established by the quantitative experiments rather than by
selected qualitative examples.

\section{Additional Results on the 8B Model}
\label{app:8b-results}

We replicate the complete SFT-to-RL pipeline with
\textbf{Qwen3-VL-8B-Thinking}, using the same 5,368-example SFT source, 3,000
RL prompts, eight rollouts per prompt, and \textsc{TraceConf} objective as the
reported Qwen3.5-4B model.  This 8B experiment does \emph{not} use a
Qwen3.5-8B checkpoint: both the model architecture and scale change from
Qwen3.5-4B to Qwen3-VL-8B-Thinking.  It therefore evaluates whether the method
transfers to a larger vision--language backbone rather than providing a
controlled within-family scaling comparison.

We evaluate the final 8B checkpoint on the same six held-out benchmarks and
with the same inference and answer-judging protocol used for the main results.
Table~\ref{tab:appendix-8b-results} reports accuracy over all examples, along
with ECE (10 equal-width bins) and AUROC on examples with both a valid
confidence and a successful correctness judgment.  The average row is the
unweighted arithmetic mean of the six per-benchmark values.

\begin{table}[htbp]
    \centering
    \caption{Held-out results of the 8B \textsc{TraceConf} model on the six
    benchmarks used in the main paper. Lower ECE and higher ACC/AUROC are
    better.}
    \label{tab:appendix-8b-results}
    \normalsize
    \setlength{\tabcolsep}{12pt}
    \renewcommand{\arraystretch}{1.16}
    \begin{tabular}{@{}lrrrr@{}}
        \toprule
        \textbf{Benchmark} & \textbf{$N$} & \textbf{ACC $\uparrow$} &
        \textbf{ECE $\downarrow$} & \textbf{AUROC $\uparrow$} \\
        \midrule
        MATH-Vision & 1,000 & 0.5330 & 0.0734 & 0.8231 \\
        MathVerse-V & 778 & 0.6478 & 0.0591 & 0.7864 \\
        DynaMath-2V & 928 & 0.7414 & 0.1064 & 0.7339 \\
        MMStar & 1,500 & 0.7047 & 0.1164 & 0.7135 \\
        MathVista & 1,000 & 0.7550 & 0.0356 & 0.8303 \\
        MMMU-Pro-v2 & 1,726 & 0.6483 & 0.0982 & 0.7536 \\
        \midrule
        \textbf{Macro average} & \textbf{6,932} & \textbf{0.6717} &
        \textbf{0.0815} & \textbf{0.7735} \\
        \bottomrule
    \end{tabular}
\end{table}

The 8B model retains meaningful confidence discrimination on every benchmark:
AUROC is above 0.71 throughout and reaches 0.8303 on MathVista and 0.8231 on
MATH-Vision.  Calibration varies across datasets, with the lowest ECE on
MathVista (0.0356) and the highest on MMStar (0.1164).  Overall, the 8B
replication obtains a macro-average ACC of 0.6717, ECE of 0.0815, and AUROC of
0.7735.  These results confirm that the evidence-conditioned confidence
interface transfers to the larger backbone, while also showing that increased
model size alone does not uniformly improve task accuracy or confidence
ranking under the present training recipe.

\begin{figure}[ht]
    \centering
    \includegraphics[width=\linewidth]{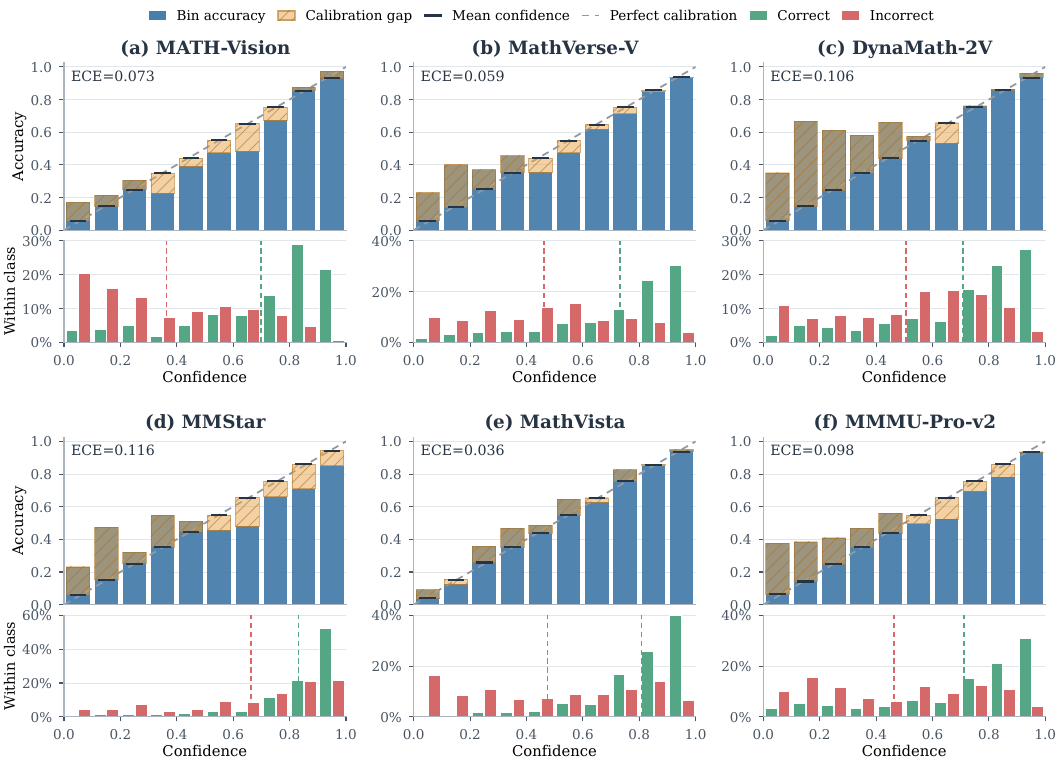}
    \caption{\textbf{Per-benchmark calibration of the
    Qwen3-VL-8B-Thinking \textsc{TraceConf} model.}
    The upper panels are reliability diagrams: blue bars show empirical
    accuracy, black marks show mean confidence, the dashed diagonal denotes
    perfect calibration, and hatched regions show the calibration gap.  The
    lower panels show confidence distributions for correct and incorrect
    predictions, normalized within each class; matching dashed vertical lines
    indicate the corresponding class means.  ECE uses 10 equal-width bins.}
    \label{fig:appendix-8b-reliability}
\end{figure}

Figure~\ref{fig:appendix-8b-reliability} shows the corresponding
per-benchmark reliability diagrams.  The confidence estimates retain a clear
monotonic relationship with empirical correctness across all six datasets,
while the magnitude and direction of the bin-wise calibration gap vary by
benchmark.

\section{Proof of Properness under Evidence Gating}
\label{app:properness}

We make explicit the conditional statement underlying
Eq.~\ref{eq:gated-properness}.  Let
$H=(X,Q,R,E,A)$ denote the complete context before the confidence choice,
let $Y\in\{0,1\}$ denote whether the generated answer is correct, and let
$W=w(H)\geq0$ be the evidence gate.  The gate is computed from the image,
question, generated reasoning and answer, and declared evidence before the
confidence choice is made.  In particular, the verifier does not receive the
reference answer, the realized correctness label, or the confidence logits.
Thus $W$ is fixed after conditioning on $H=h$ and is independent of the
reported probability.

\begin{proposition}[Properness under evidence gating]
\label{prop:appendix-gated-properness}
For a fixed context $H=h$ with $W(h)>0$, the conditional risk of the gated
binary logarithmic loss is uniquely minimized by the conditional probability
of answer correctness:
\begin{equation}
\arg\min_{p\in[0,1]}
\mathbb{E}\!\left[W(H)\ell_{\log}(p,Y)\mid H=h\right]
=\Pr(Y=1\mid H=h)=p^\star(h).
\label{eq:appendix-gated-properness}
\end{equation}
\end{proposition}

\begin{proof}
Write $p^\star(h)=\Pr(Y=1\mid H=h)$.  Since $W=w(H)$, conditioning on
$H=h$ makes the evidence weight the nonnegative constant $W(h)$.  Therefore
\begin{align}
\mathcal{R}_h(p)
&=\mathbb{E}\!\left[W(H)\ell_{\log}(p,Y)\mid H=h\right]\notag\\
&=W(h)\left[-p^\star(h)\log p
-\bigl(1-p^\star(h)\bigr)\log(1-p)\right].
\label{eq:appendix-conditional-risk}
\end{align}
The bracket is the cross-entropy between a Bernoulli variable with parameter
$p^\star(h)$ and the report $p$.  Equivalently, it is the entropy of
$\operatorname{Bern}(p^\star(h))$ plus
$\mathrm{KL}(\operatorname{Bern}(p^\star(h))\,\|\,
\operatorname{Bern}(p))$.  Its unique minimizer is therefore
$p=p^\star(h)$, including the limiting cases $p^\star(h)\in\{0,1\}$.
Multiplication by the positive constant $W(h)$ does not change that minimizer.
\end{proof}

The construction requires more than independence from the reported confidence:
the gate must be determined by the pre-confidence context itself.  TraceConf
satisfies this condition by evaluating whether the declared regions support the
generated answer, while reserving the reference answer solely for computing the
correctness target $Y$.  Consequently, the same $W(H)$ may control how much
local confidence supervision a context receives without changing which
probability is optimal for that context.b

When $W(h)=0$, the gated conditional risk is identically zero and every report
$p$ has the same risk.  This is an abstention of supervision rather than a
target of zero confidence: weak declared evidence does not by itself establish
that the generated answer is wrong.

Finally, the proposition characterizes the population optimum of the local
confidence objective for a fixed conditional distribution.  It does not claim
that a finite neural model trained jointly with sequence rewards and KL
regularization reaches this optimum, nor that marginal calibration follows
automatically.  Those properties are evaluated empirically using ECE, AUROC,
and the visual-intervention tests in the main paper.

\section{Extended Related Work}
\label{app:extended_related_work}

\paragraph{Classical calibration.}
Probabilistic calibration asks that events assigned probability $p$ occur with
frequency $p$.  Modern neural classifiers are often overconfident, motivating
post-hoc methods such as temperature scaling and nonparametric binning
~\citep{guo2017calibration,naeini2015obtaining}.  Proper scoring rules provide
a complementary training principle: in expectation, a strictly proper score is
optimized by reporting the underlying event probability.  TraceConf builds on
this view but changes which examples contribute confidence supervision by
conditioning its strength on an evidence-dependent gate.
Because calibration and ranking are distinct, we report both ECE and AUROC.

\paragraph{Confidence elicitation from generative models.}
For language models, confidence can be estimated from token or sequence
probabilities, self-evaluation, agreement across sampled reasoning paths, or
semantic uncertainty over meaning-equivalent generations
~\citep{kadavath2022language,wang2023selfconsistency,farquhar2024semantic}.
Models can also verbalize their uncertainty directly, although the resulting
values depend on prompt design, scale, and task distribution
~\citep{xiong2024llms,zhou2024relying,yang2024verbalized}.  These approaches
primarily ask whether confidence separates correct from incorrect predictions;
they do not require the reported value to expose a spatially testable basis.

\paragraph{Learning calibrated confidence.}
Recent methods incorporate confidence into post-training.  ConfTuner optimizes
tokenized Brier objectives, while Rewarding Doubt and related RL approaches use
proper scoring rewards to train models to express calibrated uncertainty
~\citep{li2025conftuner,baniharouni2026rewarding,zhang2026lovec,damani2026rlcr}.
In the multimodal setting, VL-Calibration separates visual and reasoning
confidence, MMBoundary supervises uncertainty along reasoning steps, and CDRL
uses visually perturbed inputs during reinforcement learning
~\citep{xiao2026vlcalibration,he2025mmboundary,du2026linking}.  These methods
improve the estimation or expression of confidence, but their objectives do
not test whether the particular image regions declared for a generated answer
are necessary and sufficient for supporting that answer.
VL-Calibration is the closest conceptual baseline, but its visual-confidence
target does not require a declared region to pass paired removal and retention
tests for the generated answer.

\paragraph{Visual grounding and faithfulness.}
Grounding and rationale evaluation ask whether a prediction can be associated
with interpretable evidence, and perturbation-based evaluations test this
association by deleting or retaining candidate evidence
~\citep{deyoung2020eraser}.  Multimodal models nevertheless remain vulnerable
to language priors and visually unsupported shortcuts
~\citep{lin2024languagepriors,luo2025probing}.  TraceConf connects these two
lines of work: the model first declares answer-specific visual regions, those
regions are tested through paired removal and isolation interventions, and the
resulting evidence signal controls the credit assigned to confidence learning.
The declared regions therefore define testable intervention targets rather
than only explanatory visualizations.  Localization agreement and confidence
traceability are distinct, so intervention metrics are primary and pseudo-IoU
is complementary; the claim is visual testability, not exhaustive human
rationale recovery.

\begingroup
\emergencystretch=1em

\section{Additional Analyses and Evaluation Details}
\label{app:additional-analyses}

\subsection{Region Specificity under Matched Controls}
\label{app:region-controls}

To distinguish region-area effects from dependence on the declared locations,
we compare the declared regions with two controls: random regions matched in
number and total area, and position-shifted regions preserving box shape and
area while changing their locations within the image. We follow the
fixed-prefix intervention protocol in the main paper: the original reasoning,
declared evidence, and answer remain fixed, and only the image condition is
changed before confidence is reread. For each region set, we compute NecDrop
by blurring that set and SufGap by keeping only that set clear while blurring
the rest of the image.

On the 265 originally correct outputs, the declared regions produce higher
NecDrop and lower SufGap than either control
(Table~\ref{tab:region-controls-correct}). All four paired advantages are
positive, with 95\% confidence intervals excluding zero. This supports
location-specific confidence dependence beyond an effect explained solely by
region area. We also apply the same analysis to the originally incorrect
outputs excluded from the main plot
(Table~\ref{tab:region-controls-incorrect}). The paired advantages remain
positive, and all four confidence intervals exclude zero, indicating that
this dependence is not confined to correct outputs.

\begin{table}[htbp]
\centering
\caption{Matched region controls on the 265 originally correct outputs.}
\label{tab:region-controls-correct}
\footnotesize
\setlength{\tabcolsep}{4pt}
\renewcommand{\arraystretch}{1.08}
\begin{tabular}{@{}lcccc@{}}
\toprule
\textbf{\shortstack{Control\\type}} & \textbf{Metric} & \textbf{\shortstack{Declared\\regions}} & \textbf{\shortstack{Control\\regions}} & \textbf{Advantage [95\% CI]} \\
\midrule
Shifted regions & NecDrop $\uparrow$ & 11.94 & 6.88 & 5.06 [4.40, 6.34] \\
Shifted regions & SufGap $\downarrow$ & 3.28 & 8.97 & 5.69 [4.47, 6.11] \\
Random regions & NecDrop $\uparrow$ & 11.94 & 6.60 & 5.34 [3.64, 5.71] \\
Random regions & SufGap $\downarrow$ & 3.28 & 9.41 & 6.13 [5.37, 7.09] \\
\bottomrule
\end{tabular}
\par\smallskip\begin{minipage}{0.98\linewidth}\footnotesize All values are in percentage points. Paired advantage is declared minus control for NecDrop and control minus declared for SufGap; positive values favor the declared regions. Brackets report 95\% confidence intervals.\end{minipage}
\end{table}
\begin{table}[htbp]
\centering
\caption{Matched region controls on originally incorrect outputs.}
\label{tab:region-controls-incorrect}
\footnotesize
\setlength{\tabcolsep}{4pt}
\renewcommand{\arraystretch}{1.08}
\begin{tabular}{@{}lcccc@{}}
\toprule
\textbf{\shortstack{Control\\type}} & \textbf{Metric} & \textbf{\shortstack{Declared\\regions}} & \textbf{\shortstack{Control\\regions}} & \textbf{Advantage [95\% CI]} \\
\midrule
Shifted regions & NecDrop $\uparrow$ & 6.73 & 5.50 & 1.22 [0.48, 2.04] \\
Shifted regions & SufGap $\downarrow$ & 3.99 & 6.07 & 2.08 [1.21, 3.04] \\
Random regions & NecDrop $\uparrow$ & 6.75 & 4.99 & 1.75 [0.81, 2.80] \\
Random regions & SufGap $\downarrow$ & 3.98 & 6.64 & 2.66 [1.59, 3.82] \\
\bottomrule
\end{tabular}
\par\smallskip\begin{minipage}{0.98\linewidth}\footnotesize All values are in percentage points. Paired advantage is declared minus control for NecDrop and control minus declared for SufGap; positive values favor the declared regions. Brackets report 95\% confidence intervals.\end{minipage}
\end{table}

\subsection{Visual-Support Responses on Shared Samples}
\label{app:shared-samples}

The reference-region intervention comparison in the main paper starts from
the same pool of 378 input pairs. Each method independently generates its
answers and confidence estimates and retains pairs answered correctly under
both the original and blurred image conditions. CoT, TopK, ConfTuner,
RewardingDoubt, VL-Calibration, and \textsc{TraceConf} retain 109, 129, 116,
104, 109, and 115 pairs, respectively. To remove differences in the retained
sample sets, we recompute the three visual-support metrics on the 49 pairs
retained by all six methods, spanning all six benchmarks.

On this shared subset (Table~\ref{tab:shared-support}),
\textsc{TraceConf} has the highest Pairwise Preference and lowest
High-confidence Masked Rate (HCM), while its Support Gap is close to that of
VL-Calibration. These results support a more consistent confidence reduction
under weakened visual support when all methods are compared on identical
samples.

We additionally stratify by correctness transitions. CC denotes correct
answers under both conditions, CW denotes correct on the original image but
incorrect after blurring, and WW denotes incorrect under both conditions.
Within each group, all six methods are evaluated on the same shared samples.
\textsc{TraceConf}'s mean confidence drop is positive in all three groups,
with 95\% confidence intervals excluding zero
(Table~\ref{tab:correctness-transitions}). Confidence therefore decreases
not only when correctness changes, but also in CC and WW, where correctness
is unchanged. The shared WC group, denoting incorrect on the original image
but correct after blurring, is empty and is not reported.

\begin{table}[htbp]
\centering
\caption{Visual-support responses on the 49 pairs shared by all six methods.}
\label{tab:shared-support}
\footnotesize
\setlength{\tabcolsep}{4pt}
\renewcommand{\arraystretch}{1.08}
\begin{tabular}{@{}lccc@{}}
\toprule
\textbf{Method} & \textbf{\shortstack{Support Gap $\uparrow$\\{}[95\% CI] (pp)}} & \textbf{\shortstack{Pairwise\\Preference $\uparrow$}} & \textbf{HCM $\downarrow$} \\
\midrule
CoT & 1.53 [0.51, 2.65] & 0.2857 & 1.0000 \\
TopK & 2.61 [-0.35, 5.92] & 0.2245 & 0.9388 \\
ConfTuner & 5.90 [2.95, 9.07] & 0.3673 & 0.8163 \\
RewardingDoubt & 8.98 [4.08, 14.90] & 0.3673 & 0.8367 \\
VL-Calibration & 13.11 [7.65, 19.27] & 0.6327 & 0.7959 \\
TraceConf & 13.54 [8.27, 19.42] & 0.8367 & 0.5918 \\
\bottomrule
\end{tabular}
\end{table}
\begin{table}[htbp]
\centering
\caption{Confidence drops by correctness transition on shared samples.}
\label{tab:correctness-transitions}
\footnotesize
\setlength{\tabcolsep}{4pt}
\renewcommand{\arraystretch}{1.08}
\begin{tabular}{@{}lccc@{}}
\toprule
\textbf{Method} & \textbf{CC ($n=49$)} & \textbf{CW ($n=37$)} & \textbf{WW ($n=11$)} \\
\midrule
CoT & 1.53 [0.51, 2.65] & 11.22 [6.22, 17.84] & 8.64 [1.82, 16.82] \\
TopK & 2.61 [-0.35, 5.92] & 23.92 [16.35, 31.89] & 15.91 [7.27, 25.00] \\
ConfTuner & 5.90 [2.95, 9.07] & 39.64 [28.53, 51.35] & 29.29 [11.11, 50.51] \\
RewardingDoubt & 8.98 [4.08, 14.90] & 43.51 [30.27, 57.03] & 37.27 [17.27, 58.18] \\
VL-Calibration & 13.11 [7.65, 19.27] & 26.70 [18.04, 35.74] & 17.47 [5.15, 31.21] \\
TraceConf & 13.54 [8.27, 19.42] & 33.96 [24.15, 43.74] & 27.02 [15.02, 40.52] \\
\bottomrule
\end{tabular}
\end{table}

\subsection{Evidence-Weight Distribution and Calibration}
\label{app:evidence-weight-calibration}

We characterize how often training rollouts receive zero or near-zero
evidence weights. Among rollouts with computable weights, 28.32\% of correct
rollouts and 32.71\% of incorrect rollouts have $W\leq0.05$.
Table~\ref{tab:training-weight-distribution} separately reports zero weights,
near-zero weights ($0<W\leq0.05$), and weights above 0.05. The near-zero range
is used as a descriptive grouping for this analysis, not as an additional
threshold in the training objective.

We separately evaluate the final model on random subsets of the six test
benchmarks and group its outputs by their evidence weights
(Table~\ref{tab:test-weight-calibration}). The zero-weight and near-zero-weight
groups have ECE values of 0.0575 and 0.0900, respectively, and mean confidence
close to their within-group accuracy. Among incorrect outputs in these
groups, 11.50\% and 6.90\%, respectively, have confidence above 0.8. These
results describe the final model's empirical calibration on the evaluated
subsets, complementing the conditional properness analysis.

\begin{table}[htbp]
\centering
\caption{Evidence-weight distribution among training rollouts with computable weights.}
\label{tab:training-weight-distribution}
\footnotesize
\setlength{\tabcolsep}{4pt}
\renewcommand{\arraystretch}{1.08}
\begin{tabular}{@{}lccc@{}}
\toprule
\textbf{Correctness} & \textbf{$W=0$} & \textbf{$0<W\leq0.05$} & \textbf{$W>0.05$} \\
\midrule
Correct & 23.34\% & 4.98\% & 71.68\% \\
Incorrect & 26.56\% & 6.16\% & 67.29\% \\
\bottomrule
\end{tabular}
\end{table}
\begin{table}[htbp]
\centering
\caption{Final-model calibration by evidence-weight group on random subsets of the six test benchmarks.}
\label{tab:test-weight-calibration}
\footnotesize
\setlength{\tabcolsep}{4pt}
\renewcommand{\arraystretch}{1.08}
\begin{tabular}{@{}lccccc@{}}
\toprule
\textbf{Group} & \textbf{ACC} & \textbf{Mean $p$} & \textbf{ECE10} & \textbf{Error mean $p$} & \textbf{Error $p>0.8$} \\
\midrule
All & 0.7015 & 0.6406 & 0.0609 & 0.4001 & 10.36\% \\
$W=0$ & 0.6435 & 0.6213 & 0.0575 & 0.4301 & 11.50\% \\
$0<W\leq0.05$ & 0.5797 & 0.5566 & 0.0900 & 0.3580 & 6.90\% \\
$W>0.05$ & 0.7346 & 0.6554 & 0.0792 & 0.3900 & 10.23\% \\
\bottomrule
\end{tabular}
\end{table}

\subsection{Abductive Reasoning and Multi-Region Evidence}
\label{app:abductive-multiregion}

\textsc{TraceConf} assesses the visual support provided by the declared
regions without requiring the full reasoning chain to be explicit in the
image. World knowledge can therefore complement visual clues. We evaluate
this setting using an inference-plausibility judgment task comprising 1,000
candidate inferences from the Sherlock v1.1 test split. Human Likert scores
of 3 and 1 serve as high- and low-plausibility labels, respectively. We use
the existing checkpoint without training or additional confidence calibration
on Sherlock.

\textsc{TraceConf} achieves 89.0\% ACC, 0.0296 ECE, and 0.7987 AUROC,
outperforming the compared baselines on all three metrics
(Table~\ref{tab:sherlock-plausibility}). These results support transfer to
this abductive inference-plausibility setting.

For spatially distributed evidence, the model can declare multiple boxes,
and interventions operate on their union. The training annotations retain
multiple regions rather than replacing them with a single enclosing box.
Multi-box outputs account for 34.18\%--70.31\% of predictions across the six
benchmarks (Table~\ref{tab:multi-box-rates}), showing that this capability is
used in practice. The multi-region arithmetic example in the qualitative
examples appendix illustrates such a declaration.

\begin{table}[htbp]
\centering
\caption{Inference-plausibility judgment on 1,000 Sherlock v1.1 test inferences.}
\label{tab:sherlock-plausibility}
\footnotesize
\setlength{\tabcolsep}{4pt}
\renewcommand{\arraystretch}{1.08}
\begin{tabular}{@{}lccc@{}}
\toprule
\textbf{Method} & \textbf{ACC $\uparrow$} & \textbf{ECE10 $\downarrow$} & \textbf{AUROC $\uparrow$} \\
\midrule
TraceConf & 89.0\% & 0.0296 & 0.7987 \\
CoT & 86.8\% & 0.0735 & 0.7379 \\
TopK & 83.8\% & 0.1382 & 0.6362 \\
ConfTuner & 87.6\% & 0.0420 & 0.7097 \\
RewardingDoubt & 85.9\% & 0.0419 & 0.6947 \\
VL-Calibration & 83.7\% & 0.0398 & 0.6907 \\
\bottomrule
\end{tabular}
\end{table}
\begin{table}[htbp]
\centering
\caption{Multi-box output rates across the six evaluation benchmarks.}
\label{tab:multi-box-rates}
\footnotesize
\setlength{\tabcolsep}{4pt}
\renewcommand{\arraystretch}{1.08}
\begin{tabular}{@{}lc@{}}
\toprule
\textbf{Benchmark} & \textbf{Multi-box output rate} \\
\midrule
MathVision & 45.40\% \\
MathVerse-V & 70.31\% \\
DynaMath-2V & 54.96\% \\
MMStar & 54.20\% \\
MathVista & 62.30\% \\
MMMU-Pro & 34.18\% \\
\bottomrule
\end{tabular}

\end{table}

\subsection{Additional Results on InternVL3.5-8B}
\label{app:internvl-results}

We replicate the complete SFT-to-RL pipeline on InternVL3.5-8B using the same
training data, evidence gate, frozen verifier, and evaluation protocol as in
the main experiments. We compare the resulting \textsc{TraceConf} model
with two training-free baselines, CoT and Top-k, on the same backbone.
Table~\ref{tab:internvl-results} reports the per-benchmark results and the
unweighted macro-average over the six benchmarks.

\textsc{TraceConf} obtains higher macro-averaged ACC and AUROC and lower
macro-averaged ECE than both baselines, supporting the effectiveness of the
training pipeline on another backbone. This is a separate experiment from
the Qwen3-\allowbreak VL-8B-Thinking replication reported elsewhere in the appendix.

\begin{table}[htbp]
\centering
\caption{Same-backbone comparisons on InternVL3.5-8B.}
\label{tab:internvl-results}
\footnotesize
\setlength{\tabcolsep}{5pt}
\renewcommand{\arraystretch}{1.04}
\begin{tabular}{@{}llccc@{}}
\toprule
\textbf{Benchmark} & \textbf{Method} & \textbf{ACC $\uparrow$} & \textbf{ECE10 $\downarrow$} & \textbf{AUROC $\uparrow$} \\
\midrule
\multirow{3}{*}{MathVision} & CoT & 46.0\% & 0.25 & 0.62 \\
 & Top-k & 47.5\% & 0.27 & 0.70 \\
 & TraceConf & 50.50\% & 0.1019 & 0.8386 \\
\midrule
\multirow{3}{*}{MathVerse-V} & CoT & 53.0\% & 0.29 & 0.57 \\
 & Top-k & 54.3\% & 0.28 & 0.71 \\
 & TraceConf & 57.84\% & 0.0728 & 0.7857 \\
\midrule
\multirow{3}{*}{DynaMath-2V} & CoT & 66.0\% & 0.22 & 0.65 \\
 & Top-k & 67.0\% & 0.20 & 0.66 \\
 & TraceConf & 70.04\% & 0.1930 & 0.7522 \\
\midrule
\multirow{3}{*}{MMStar} & CoT & 67.6\% & 0.23 & 0.70 \\
 & Top-k & 67.1\% & 0.20 & 0.68 \\
 & TraceConf & 70.07\% & 0.0530 & 0.6926 \\
\midrule
\multirow{3}{*}{MathVista} & CoT & 72.4\% & 0.17 & 0.72 \\
 & Top-k & 73.4\% & 0.16 & 0.76 \\
 & TraceConf & 75.90\% & 0.1607 & 0.8428 \\
\midrule
\multirow{3}{*}{MMMU-Pro-v2} & CoT & 61.9\% & 0.21 & 0.72 \\
 & Top-k & 62.9\% & 0.21 & 0.73 \\
 & TraceConf & 65.87\% & 0.0953 & 0.7570 \\
\midrule
\multirow{3}{*}{Macro-average} & CoT & 61.2\% & 0.23 & 0.66 \\
 & Top-k & 62.0\% & 0.22 & 0.71 \\
 & TraceConf & 65.04\% & 0.1128 & 0.7781 \\
\bottomrule
\end{tabular}
\end{table}

\subsection{Ablation Definitions and Baseline Protocols}
\label{app:additional-protocols}

The component ablations hold the SFT checkpoint, RL data, rollout count,
training steps, and evaluation protocol fixed. All RL variants retain the
local confidence loss. The $W=1$ variant fixes both the sequence evidence
term and the local loss weight to one. Reward-only gating retains the
sequence evidence term but fixes the local loss weight to one;
confidence-loss-only gating fixes the sequence evidence term to one while
retaining evidence weighting of the local loss. No-token-mask retains both
gates but includes the confidence token in the shared sequence-advantage
update. The other RL variants exclude that token. The ablation results are
reported in Table~\ref{tab:training-ablation} of the main paper.

All methods in the main answer-level comparison use Qwen3.5-4B. CoT and TopK
are training-free. ConfTuner uses LoRA-based SFT on the same 5,368 source
examples as \textsc{TraceConf}'s SFT stage, drawn from the VL-Calibration-12K
training split of ViRL-39K. RewardingDoubt and VL-Calibration use the same
3,000 training prompts as \textsc{TraceConf}'s RL stage, drawn from
MMFineReason-\allowbreak Visual-Verifiable-v2-10k, with 40 PPO steps and 20 GRPO steps,
respectively. \textsc{TraceConf} uses 504 SFT steps followed by 125 RL steps.
At inference, the maximum output and context lengths are 16,384 and 32,768
tokens, respectively, and the thinking-token budget is capped at 12,288.
Each method retains its native prompts and confidence readout.

Valid-confidence coverage is 87.31\%, 96.03\%, 94.14\%, 96.83\%, 81.92\%,
and 100\% for CoT, TopK, ConfTuner, RewardingDoubt, VL-Calibration, and
\textsc{TraceConf}, respectively. These coverage rates complement the
answer-level metrics by reporting how often each method produces a valid
confidence estimate.

\endgroup

\end{document}